\documentclass[10pt,twocolumn,letterpaper]{article}
\usepackage[pagenumbers]{cvpr}
\usepackage[T1]{fontenc}
\usepackage{amsmath,amssymb,graphicx,booktabs,multirow,tabularx}
\usepackage{algorithm,algpseudocode}
\usepackage{xspace}
\usepackage{array,tabularx}
\usepackage{colortbl}
\definecolor{oursblue}{RGB}{232,246,249}

\newcommand{\qmc}{Q^{\mathrm{MCTS}}}
\newcommand{\qhat}{\widehat{Q}_{\phi}}
\newcommand{\Lsuccess}{\mathcal{L}_{\mathrm{success}}}
\newcommand{\Ltree}{\mathcal{L}_{\mathrm{tree}}}

\DeclareMathOperator{\clip}{clip}

\definecolor{cvprblue}{rgb}{0.21,0.49,0.74}
\usepackage[pagebackref,breaklinks,colorlinks,allcolors=cvprblue]{hyperref}
\hypersetup{
  pdftitle={Structured Experience Distillation for VLA Self-Improvement},
  pdfauthor={Yuchen Yang, Yue Wu, Shilin Zhang, Wenhao Wu, Xinyi Xie, Rui Wang, Pichao Wang, Junyan Wang, Zhenhong Sun, Zhi Wang}
}

\usepackage{placeins}

\usepackage{listings}
\usepackage{needspace}
\usepackage[most]{tcolorbox}
\newtcolorbox{interfacebox}[2][]{colback=white,colframe=black!45,
  boxrule=0.5pt,arc=0pt,left=5pt,right=5pt,top=4pt,bottom=4pt,
  title={#2},fonttitle=\small\bfseries,coltitle=black,colbacktitle=black!5,
  breakable,before skip=7pt,after skip=7pt,#1}
\lstdefinestyle{suppprompt}{basicstyle=\ttfamily\footnotesize,
  columns=fullflexible,breaklines=true,breakatwhitespace=false,
  keepspaces=true,showstringspaces=false,aboveskip=3pt,belowskip=3pt,
  frame=single,framerule=0.4pt,rulecolor=\color{black!45},
  xleftmargin=3pt,xrightmargin=3pt,framesep=3pt,
  literate={’}{{'}}1}

\title{Structured Experience Distillation for VLA Self-Improvement}
\author{
Yuchen Yang$^{1}$\quad
Yue Wu$^{1}$\quad
Shilin Zhang$^{1}$\quad
Wenhao Wu$^{1}$\quad
Xinyi Xie$^{1}$\\
Rui Wang$^{2}$\quad
Pichao Wang$^{3}$\textsuperscript{*}\quad
Junyan Wang$^{4}$\quad
Zhenhong Sun$^{5}$\quad
Zhi Wang$^{1}$\\[4pt]
{\normalsize $^{1}$Nanjing University \quad $^{2}$Ningbo University \quad $^{3}$NVIDIA}\\
{\normalsize $^{4}$University of Adelaide \quad $^{5}$Australian National University}\\[2pt]
{\scriptsize\texttt{\{ycyang,yue-wu,shilinzhang,wenhaowu,xinyixie\}@smail.nju.edu.cn, wangrui2@nbu.edu.cn, pichaowang@gmail.com}}\\
{\scriptsize\texttt{junyan.wang@adelaide.edu.au, zhenhong.sun@anu.edu.au, zhiwang@nju.edu.cn}}\\
{\small Code: \url{https://github.com/NJU-RL/StED}}
}

\begin{document}
\maketitle
\AddToShipoutPicture*{%
  \AtPageLowerLeft{%
    \put(58pt,50pt){\parbox[b]{236pt}{%
      \rule{94pt}{0.4pt}\par
      \vspace{2pt}%
      {\footnotesize \textsuperscript{*} This work does not relate to the author's position at Nvidia.}%
    }}%
  }%
}
\begin{abstract}
Recursive self-improvement (RSI) of vision-language-action (VLA) models requires turning limited interactions into effective supervision.
Homogeneous collection and uniform imitation underuse the structure of successful experience, restricting behavioral coverage across trajectories and overlooking action-value differences among alternatives from the same state.
Our diagnostic study shows that broader behavioral coverage and evaluation-guided supervision both promote subsequent policy improvement.
Building on this observation, we propose \textbf{StED} (\textbf{St}ructured \textbf{E}xperience \textbf{D}istillation), which converts search experience into structured supervision, capturing diverse successful behaviors and their relative action values to support recursive VLA self-improvement.
StED uses Monte Carlo tree search with enhanced branch exploration to efficiently acquire diverse successful behaviors and record the outcomes of alternative actions from shared states.
It distills this experience through the policy's native supervised objective, using empirical action values backed up during search to give higher-value actions greater influence while retaining multiple successful alternatives.
The updated policy proposes actions for the next round, while a Q-evaluator trained on search outcomes guides further search.
StED improves direct-policy success by \textbf{8.1 points} on RoboTwin 2.0 and \textbf{27.2 points} on EB-Habitat. After three rounds, Qwen3.5-4B surpasses Qwen3.5-27B by \textbf{6.7 points} on EB-Habitat. On an AgileX PiPER-X dual-arm robot, StED raises success from 38.3\% to 57.8\% (\textbf{+19.5 points}) across six real-world manipulation tasks.

\end{abstract}

\section{Introduction}
\label{sec:intro}
\begin{figure}[!t]
\centering
\includegraphics[width=\linewidth]{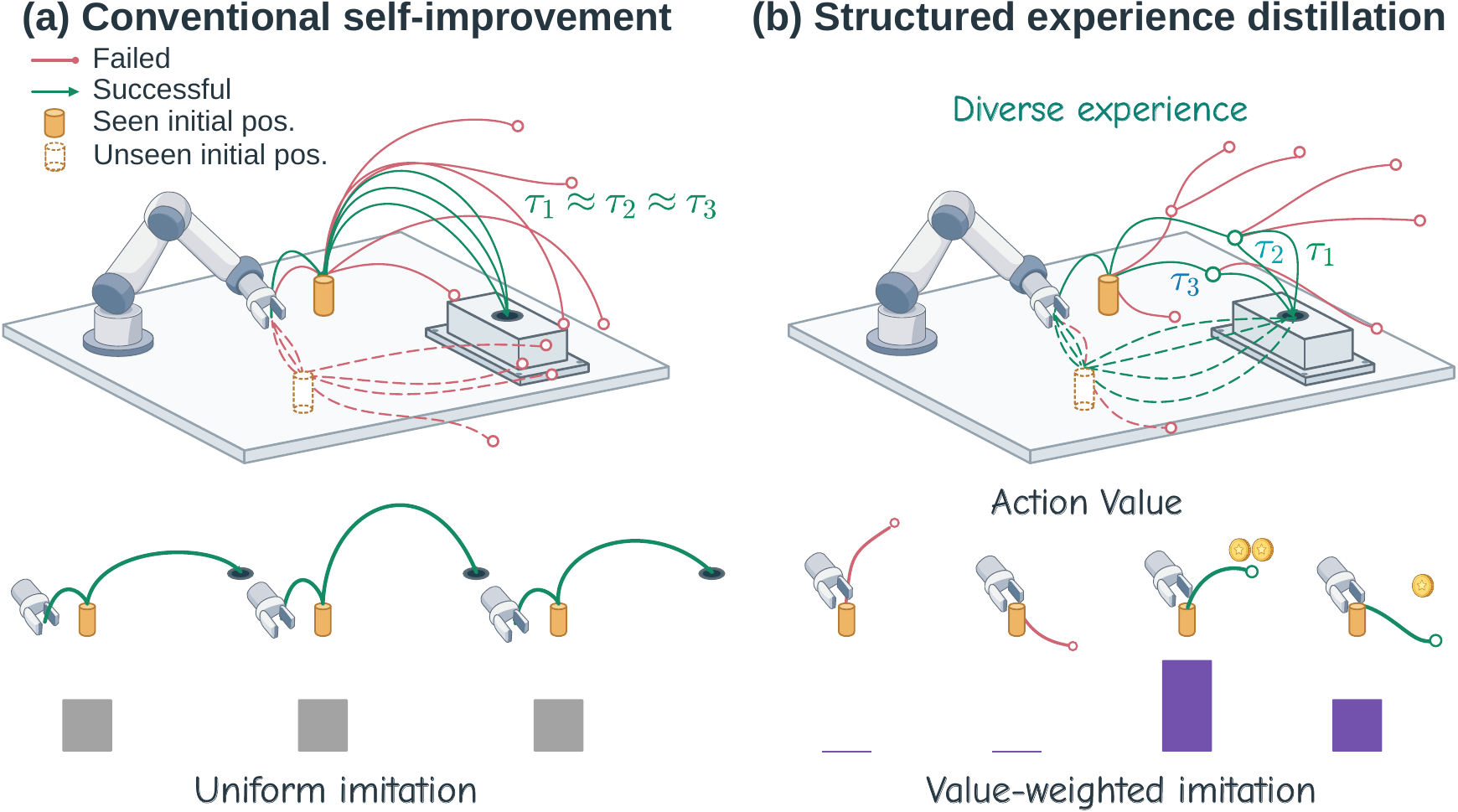}
\caption{\textbf{VLA self-improvement through structured experience distillation.}
\textbf{(a)} Homogeneous successful rollouts restrict behavioral coverage, while uniform imitation overlooks action-value differences.
\textbf{(b)} StED distills this experience structure into policy supervision that retains diverse successful behaviors and emphasizes higher-value actions from shared states, supporting better generalization and more efficient recursive self-improvement.}
\label{fig:first}
\end{figure}

Vision-language-action (VLA) models translate visual observations and language instructions into executable robot actions, enabling generalist manipulation through large-scale pretraining~\cite{zitkovich2023rt2,ghosh2024octo,kim2024openvla}.
Generative action models capture multimodal robot behaviors through diffusion or flow matching~\cite{chi2023diffusionpolicy,liu2024rdt1b,black2024pi0}.
Collecting additional human demonstrations remains costly, motivating VLA policies that improve through their own interactions in simulation and the real world~\citep{lu2025vlarl,seyedghasemipour2025selfimproving}.
Recursive self-improvement (RSI) offers a promising route toward this goal: an agent collects experience, learns from feedback, and uses the updated policy to generate the next round of training data~\citep{zelikman2022star,singh2024restem,yuan2024selfrewarding,zhang2024restmcts}.
Recent VLA approaches improve policies through reward-driven optimization of interaction data~\cite{li2025simplevlarl,physicalintelligence2025pistar06} or supervised refinement on improved or verified rollouts~\cite{xiao2025pld,zhang2026veritas}.
Complementary efforts adapt experience generation through failure-guided skill practice~\cite{li2026sees,lang2026embodirsi} and iterative co-improvement of policies and world models that generate additional training rollouts~\cite{guo2026vlaw,jiang2026wovr}.

The effectiveness of this iterative process depends on how interaction experience is translated into policy supervision.
For robot tasks, successful experience carries structure both across trajectories and within individual states.
Across trajectories, different grasps, approach paths, and subtask orders offer alternative ways of completing the same task, providing behavioral coverage that can support adaptation to changing execution conditions~\cite{kumar2020onesolution}.
Within a state, alternative actions observed in successful rollouts can still differ in expected downstream return~\cite{peng2019awr,physicalintelligence2025pistar06,xie2026sva}.
However, collection dominated by familiar behaviors underrepresents alternative successful strategies~\cite{kong2026extoken}, while uniform imitation overlooks the relative values of successful action candidates.
This raises a central question: \emph{how can a VLA turn the structure of successful experience into effective supervision under a limited interaction budget?}

To examine how this structure supports learning, we conduct controlled diagnostics within a single policy-refinement round, matching initialization, data quantity, and training budgets (Sec.~\ref{sec:pre_study}).
Across trajectories, broader coverage of successful behaviors yields greater policy improvement than homogeneous experience (Fig.~\ref{fig:diagnostic}a).
Within states, weighting identical successful action samples by empirical action values yields greater gains than uniform imitation while retaining multiple successful alternatives (Fig.~\ref{fig:diagnostic}b).
Together, these findings motivate \emph{structured experience distillation}: translating behavioral alternatives and their relative action values into effective policy supervision.

Building on these findings, we propose \textbf{StED} (\textbf{St}ructured \textbf{E}xperience \textbf{D}istillation), a framework that converts interaction experience into structured supervision for recursive VLA self-improvement.
First, we implement experience acquisition using Monte-Carlo tree search (MCTS) with enhanced branch exploration for offline collection in simulation, efficiently obtaining diverse successful trajectories and action evaluations from shared states.
Then, we distill this structured experience through the policy's native supervised objective, reweighting successful action samples using empirical action values backed up during search.
This gives higher-value actions greater influence while retaining multiple successful alternatives as training targets.
Across RSI rounds, the refined policy supplies new action proposals and a Q-evaluator trained on search outcomes guides further search, closing the recursive loop of structured experience acquisition, evaluation, and distillation.
StED is compatible with real-world robotics workflows that combine simulation-based training with adaptation from real executions~\cite{jiang2025transic,lang2026embodirsi}.
Independent rollouts can supply successful trajectories and return supervision for adaptation, while the distilled policy executes directly without simulator access or test-time search.

Over two to three refinement rounds, StED improves direct-policy success by \textbf{8.1}, \textbf{27.2}, and \textbf{16.2} points on RoboTwin 2.0, EB-Habitat, and EB-Navigation, respectively, without test-time search or evaluator scoring. The refined 4B policy surpasses its 27B counterpart on both EmbodiedBench environments, with a \textbf{6.7-point} lead on EB-Habitat. On an AgileX PiPER-X dual-arm robot, success rises from 38.3\% to 57.8\% (\textbf{+19.5 points}) across six real-world manipulation tasks.

\section{Related Work}
\label{sec:related}
\textbf{VLA Self-Improvement}
combines \textit{reward-driven optimization}, \textit{rollout distillation}, and \textit{adaptive experience generation}.
First, reward-driven methods such as VLA-RL~\cite{lu2025vlarl}, SimpleVLA-RL~\cite{li2025simplevlarl}, and RIPT-VLA~\cite{tan2025riptvla} optimize interaction returns under sparse feedback.
Second, rollout distillation uses residual-RL recovery trajectories in PLD~\cite{xiao2025pld} or verified executions in VERITAS~\cite{zhang2026veritas} for supervised refinement.
Third, adaptive experience generation targets failed skills in SEES~\cite{li2026sees} or corrective data collection in EmbodiRSI~\cite{lang2026embodirsi}, focusing practice on current weaknesses.
Within this direction, VLAW~\cite{guo2026vlaw} and WoVR~\cite{jiang2026wovr} generate rollouts with learned simulators, reducing physical interaction demands while depending on model fidelity.
These strategies depend on sufficient exploration, reliable verification, and broad training coverage.
Complementing policy updates, V-GPS~\cite{nakamoto2025vgps} and RoboMonkey~\cite{kwok2025robomonkey} use values or verifiers for deployment-time action selection.
StED instead turns successful experience into structured policy supervision, capturing behavioral coverage across trajectories and relative action values within states.

\textbf{Structure in Successful Experience.}
\emph{Across trajectories, behavioral coverage} concerns the range of available strategies.
Robot imitation depends on demonstration quality~\cite{mandlekar2022robomimic}, while diverse skills and near-optimal behaviors support downstream adaptation~\cite{eysenbach2019diayn,kumar2020onesolution}.
ExToken uses behavioral priors to broaden VLA exploration~\cite{kong2026extoken}; DIVER~\cite{hu2026diver} and DRIFT~\cite{liu2026drift} promote diversity in reasoning and image generation, respectively.
\emph{Within a state, relative action values} distinguish alternative actions by their expected downstream returns.
AWR~\cite{peng2019awr}, AWAC~\cite{nair2020awac}, and IQL~\cite{kostrikov2022iql} convert estimated advantages into training weights, emphasizing actions with higher expected returns.
Diffusion-QL couples expressive generative action models with Q-guided improvement~\cite{wang2023diffusionql}, while RECAP conditions VLA training on advantages~\cite{physicalintelligence2025pistar06}.
StED distills the structure of successful experience into policy supervision for recursive self-improvement.

\textbf{Distilling Search Experience into Policies.}
Guided policy search uses trajectory optimization to guide controller learning~\cite{levine2013guidedpolicysearch}.
Expert iteration~\cite{anthony2017expertiteration} and AlphaZero~\cite{silver2018alphazero} alternate tree search with policy learning; MuZero extends this loop to learned dynamics~\cite{schrittwieser2020muzero}.
STaR~\cite{zelikman2022star} and ReST$^{\mathrm{EM}}$~\cite{singh2024restem} learn from correct model-generated solutions.
Process supervision evaluates intermediate reasoning decisions~\cite{lightman2024verify}, with Math-Shepherd~\cite{wang2024mathshepherd} and OmegaPRM~\cite{luo2024omegaprm} generating labels through sampled continuations or tree search.
ReST-MCTS*~\cite{zhang2024restmcts} and rStar-Math~\cite{guan2025rstarmath} iteratively improve policies and evaluators using search-generated traces; MCTS-DPO~\cite{xie2024mctsdpo} derives step-level preferences.
Together, these methods exploit both successful solution traces and evaluations of intermediate decisions as learning signals.
In robotics, SVA~\cite{xie2026sva} trains an evaluator for action selection with a frozen VLA.
StED distills successful behaviors and relative action values into the policy for direct execution.

\begin{figure*}[t]
\centering
\includegraphics[width=\textwidth]{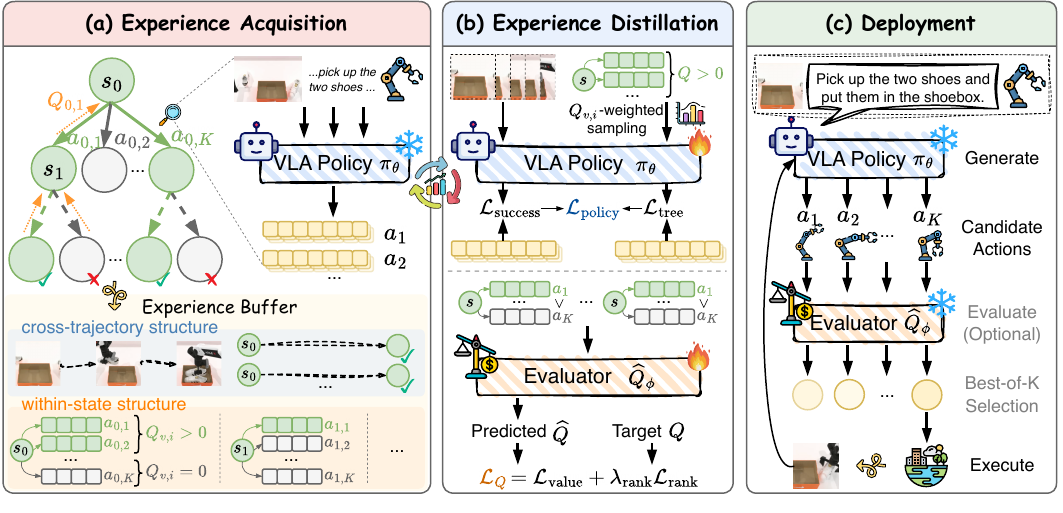}
\caption{Overview of StED. (a)~\textbf{Experience acquisition}: the VLA policy proposes candidate actions for MCTS with enhanced branch exploration, and the buffer stores two structures: distinct successful trajectories (cross-trajectory) and shared-state candidate groups with values $Q_{v,i}$ (within-state). (b)~\textbf{Experience distillation}: the policy is trained with its native objective on successful trajectories ($\Lsuccess$) and $Q_{v,i}$-weighted successful candidates ($\Ltree$), while the evaluator $\qhat$ learns from all candidates. Both then supply proposals and search priors for the next round. (c)~\textbf{Deployment}: the refined policy executes directly, optionally with $\qhat$ selecting among its proposals.}
\label{fig:overview}
\end{figure*}

\section{The Learning Value of Experience Structure}
\label{sec:pre_study}

We examine whether the structure of successful experience provides more effective supervision for policy improvement, considering behavioral coverage across trajectories and relative action values within states.
Each diagnostic matches initialization, data quantity, and training budgets between the compared groups, and evaluates the updated policies by direct execution without test-time search or evaluator-based action selection.

\begin{figure}[t]
\centering
\includegraphics[width=\linewidth]{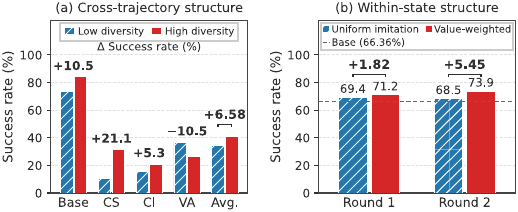}
\caption{\textbf{The learning value of experience structure.}
(a) High- versus low-diversity successful experience defined by GAK similarity under matched data and training budgets.
(b) Uniform versus value-weighted supervision on identical successful candidates.}
\label{fig:diagnostic}
\end{figure}

\textbf{Behavioral coverage across trajectories improves policy learning.}
On EB-Habitat in EmbodiedBench~\cite{yang2025embodiedbench}, we construct a common pool of successful trajectories by independently sampling a frozen Qwen3.5-4B policy.
We use normalized Global Alignment Kernel (GAK) similarity~\cite{cuturi2011gak} to select high- and low-diversity subsets with lower and higher mean pairwise similarity, respectively.
We match the initial scenes, trajectory-length distributions, and number of unique state-action pairs, and train both groups with uniform imitation under the same optimization budget.
The high-diversity group yields 40.79\% direct-policy success versus 34.21\% for the low-diversity group (Fig.~\ref{fig:diagnostic}a), indicating that broader coverage of successful alternatives provides more effective supervision at a matched data budget.

\textbf{Within-state action values improve learning from the same successful experience.}
On RoboTwin 2.0~\cite{chen2025robotwin2}, we fix groups of successful action candidates from shared states, with empirical action values backed up during search.
We compare uniform and value-weighted supervision using identical states, successful candidates, policy initialization ($\pi_{0.5}$), and training budgets.
Only the sampling probabilities over successful candidates differ; both groups use the same native supervised objective.
We repeat this comparison over two consecutive rounds, each group continuing from its own round-1 checkpoint.
Value-weighted supervision outperforms uniform imitation in both rounds, by 1.8 points in round 1 (71.2\% vs.\ 69.4\%) and 5.5 points in round 2 (73.9\% vs.\ 68.5\%) (Fig.~\ref{fig:diagnostic}b), showing that relative action values improve learning even when the successful candidate set is unchanged.

Together, these diagnostics motivate structured experience distillation: transferring both successful behavioral alternatives and their action values into policy supervision.

\section{Method}
\label{sec:method}

A search tree is a structured record of experience.
From shared states, it branches into alternative actions, some of which lead to distinct successful solutions and some of which outperform their siblings.
Distilling the tree as independent successful trajectories flattens this structure: it discards which trajectories branch from the same state and how their actions compare, and in common practice keeps only one solution per scene.
StED instead converts the tree into structured supervision (Fig.~\ref{fig:overview}).
Each round acquires experience that exposes the two structures examined in Sec.~\ref{sec:pre_study} (Sec.~\ref{sec:search}), distills both into the policy through its native objective (Sec.~\ref{sec:distill}), and uses the distilled policy to propose actions for the next round (Sec.~\ref{sec:iteration}).

\subsection{Problem Setup}
\label{sec:problem_setup}
Let $\pi_\theta(a\mid x)$ be a VLA policy, where $x$ collects visual observations, robot state, and a language instruction, and $a$ is a continuous action chunk or an executable action sequence.
Each episode ends with a binary success outcome $y\in\{0,1\}$.
A restorable environment state lets search execute different actions from the same context: node $v$ stores state $s_v$ with context $x_v$ and $K$ candidates $a_{v,i}\sim\pi_{\theta_r}(\cdot\mid x_v)$ proposed by the round-$r$ policy.
The empirical action value $Q_{v,i}=\qmc(s_v,a_{v,i})$ is the mean discounted return backed up through $a_{v,i}$ over the $N(s_v,a_{v,i})$ simulations that traverse it, and $\mathcal{C}_v$ denotes the valid executed candidates.
Since rewards are nonnegative and success is rewarded, $Q_{v,i}>0$ indicates that $a_{v,i}$ has an observed successful continuation; we call such $(x_v,a_{v,i})$ a successful action sample.

Search experience carries two structures, corresponding to the two diagnostics in Sec.~\ref{sec:pre_study}.
The \emph{cross-trajectory structure} is the set of distinct successful trajectories $\mathcal{D}^{\mathrm{succ}}_r$, possibly several per scene, which records the alternative ways a task is solved.
The \emph{within-state structure} is the set of shared-state groups $\mathcal{G}_v=\{(x_v,a_{v,i},Q_{v,i})\}_{i\in\mathcal{C}_v}$, which records how alternative actions from the same state compare.
Empirical values $Q_{v,i}$ weight policy distillation, whereas the learned Q-evaluator $\qhat(x,a)$, trained on these groups, only guides later search and optional deployment-time selection.

\subsection{Structured Experience Acquisition}
\label{sec:search}
Both structures must first be exposed during collection.
Independent rollouts of the current policy tend to repeat its dominant behaviors and rarely revisit the same state, so they provide few alternative solutions and no sibling comparisons.
StED therefore collects experience through Monte Carlo tree search from restorable states: branching from shared states produces the within-state structure, while enhanced branch exploration keeps search from stopping at a single solution and thereby produces the cross-trajectory structure.

\paragraph{Enhanced branch exploration.}
Search descends the tree by selecting the candidate that maximizes the PUCT score
\begin{equation}
  U(s_v,a_{v,i})=Q_{v,i}+c_{\mathrm{puct}}\,P_{v,i}\,\frac{\sqrt{\max\!\big(1,N(s_v)\big)}}{1+N(s_v,a_{v,i})},
  \label{eq:puct}
\end{equation}
where $c_{\mathrm{puct}}>0$ is the exploration constant, $P_{v,i}$ is the proposal prior, and $N(s_v)$ and $N(s_v,a_{v,i})$ are node and edge visit counts.
Each simulation executes the selected actions until success, termination, or the search horizon, and backs up the discounted return along the traversed edges.
Three choices keep search from collapsing onto a single solution: the exploration term revisits less-visited branches even after others accumulate higher returns; each root candidate receives a minimum visit quota, so that alternative initial actions obtain execution feedback; and search continues through the full budget after the first success, retaining every root-to-leaf path that ends in success.
Paths count as distinct when they diverge in the tree; no similarity-based filtering, such as the GAK measure in Sec.~\ref{sec:pre_study}, is applied.
Search thus yields both structures defined in Sec.~\ref{sec:problem_setup}: successful trajectories $\mathcal{D}^{\mathrm{succ}}_r$ and shared-state groups $\mathcal{G}_v$.

\paragraph{Evaluator-guided search.}
\label{sec:evaluator}
Empirical values become available only after a candidate is executed.
At a newly expanded node, all candidates therefore receive the same uniform base prior, and the first simulations are allocated without regard to their quality.
The Q-evaluator generalizes from previous search outcomes to unexecuted candidates and supplies this missing preference through the prior
\begin{equation}
\begin{aligned}
  P_{v,i} &= (1-\alpha)\,P^{\mathrm{base}}_{v,i} + \alpha\,P^{Q}_{v,i},\\
  P^{Q}_{v,i} &= \frac{\exp\!\big(\qhat(x_v,a_{v,i})/T_Q\big)}{\sum_{j}\exp\!\big(\qhat(x_v,a_{v,j})/T_Q\big)}.
\end{aligned}
\label{eq:prior}
\end{equation}
Here $\alpha\in[0,1]$ interpolates from the proposal prior ($\alpha=0$) to the evaluator prior ($\alpha=1$), and $T_Q$ controls prior concentration.
The base prior is uniform over the $K$ proposals when candidates are not merged by frequency, and collection starts with $\alpha=0$ before an evaluator is available.
Because the root quota and the exploration bonus remain active, guidance directs search toward higher-value branches without reducing it to the evaluator's top choice.

The evaluator is trained on the shared-state groups with
\begin{equation}
  \mathcal{L}_Q=\mathcal{L}_{\mathrm{value}}+\lambda_{\mathrm{rank}}\mathcal{L}_{\mathrm{rank}},
  \label{eq:qtraining}
\end{equation}
where $\mathcal{L}_{\mathrm{value}}$ is a Huber regression on visited candidates and $\mathcal{L}_{\mathrm{rank}}$ is a hinge loss over ordered sibling pairs with $Q_{v,i}>Q_{v,j}$.
The value loss calibrates the evaluator to search outcomes, while ranking captures relative action quality within each state.
Unlike policy refinement, which imitates only successful action samples, evaluator training also uses zero-value candidates, which indicate branches to avoid.
Complete loss definitions appear in Appendix~\ref{sec:supp_evaluator}.

\subsection{Structured Experience Distillation}
\label{sec:distill}

Sec.~\ref{sec:pre_study} shows that preserving either structure yields greater improvement than flat imitation of successful experience.
StED distills both structures through a single objective built on the policy's native supervised loss $\ell(\theta;x,a)$:
\begin{equation}
\begin{aligned}
  \Lsuccess &= \mathbb{E}_{(x,a)\sim\mathcal{D}^{\mathrm{succ}}_r}\big[\ell(\theta;x,a)\big],\\
  \mathcal{L}_{\mathrm{tree}} &= \mathbb{E}_{v}\,\mathbb{E}_{i\sim p_v}\big[\ell(\theta;x_v,a_{v,i})\big],\\
  \mathcal{L}_{\mathrm{policy}} &= \frac{\Lsuccess+\lambda\mathcal{L}_{\mathrm{tree}}}{1+\lambda}.
\end{aligned}
\label{eq:policy}
\end{equation}
$\Lsuccess$ transfers the cross-trajectory structure by imitating multiple distinct, temporally coherent solutions per scene.
$\mathcal{L}_{\mathrm{tree}}$ transfers the within-state structure through a supervision distribution $p_v$ over successful alternatives at each node.
Each term is averaged over valid elements within its own source before the two are mixed, so $\lambda$ sets the relative weight of the sources but not their per-element gradient share.
Retaining one trajectory per scene with $\lambda=0$ recovers flat success-only distillation, which uses neither structure.

\paragraph{Within-state supervision distribution.}
For a node with at least two valid candidates and distinct empirical values, we compute a relative action advantage:
\begin{equation}
\widetilde A_{v,i}=
\clip\!\left(\frac{Q_{v,i}-\bar Q_v}{\sigma_{k,d}},-c_A,c_A\right),
\label{eq:advantage}
\end{equation}
where $\bar Q_v$ is the mean over $\mathcal{C}_v$ and $\sigma_{k,d}$ is the median spread of empirical values across training nodes of task $k$ at depth $d$, falling back to the task-level and then global median when a group is small.
Centering and normalization make the clipping range comparable across nodes, tasks, and depths, and clipping limits excessive concentration on a single candidate.
The distribution then restricts these advantages to successful action samples:
\begin{equation}
p_{vi}=
\frac{\mathbf{1}\{Q_{v,i}>0\}\exp(\widetilde A_{v,i}/\tau)}
{\sum_{j\in\mathcal{C}_v}\mathbf{1}\{Q_{v,j}>0\}
\exp(\widetilde A_{v,j}/\tau)}.
\label{eq:probability}
\end{equation}
Zero-value candidates are not imitated but still train the evaluator (Eq.~\eqref{eq:qtraining}), which steers later search away from failing branches.
Advantages are computed over all valid siblings before this support is applied.
The temperature $\tau$ controls the preference for higher-value actions: larger values spread supervision across successful alternatives, while smaller values concentrate it on the best-valued candidates.
Finite $\tau$ and clipped advantages keep every successful action sample at nonzero probability, so nodes with several successful candidates retain multiple targets.

\paragraph{Native policy objectives.}
We realize $p_v$ through candidate sampling.
A training draw selects a task, a scene, and a retained node $v$, then samples $a_{v,i}\sim p_v$.
Task and scene balancing spread supervision across the collected experience, while $p_v$ determines how often each alternative is imitated within a node.
Since values only affect how often each action is sampled, every sampled action is trained with the unmodified native loss.
For continuous control, $\ell$ is the flow-matching loss
\begin{equation}
\ell_{\mathrm{FM}}(\theta;x,a)=
\mathbb{E}_{t,\epsilon}\!\left[
\|v_\theta(a_t,t,x)-(\epsilon-a)\|^2_{\mathrm{valid}}
\right],
\label{eq:fm}
\end{equation}
with $a_t=(1-t)a+t\epsilon$ and the base policy's noise and time sampling.
The validity mask restricts supervision to executed timesteps and physical action dimensions.
For executable-plan policies, $\ell$ is the standard next-token loss on the plan tokens, excluding the prompt, and $p_v$ is computed over alternative plans proposed from the same state.
Both interfaces thus share Eq.~\eqref{eq:policy} and differ only in $\ell$.

\subsection{Recursive Self-Improvement and Deployment}
\label{sec:iteration}
Secs.~\ref{sec:search} and~\ref{sec:distill} describe a single round.
StED repeats them so that each refined policy supplies the proposals for the next round of search (Alg.~\ref{alg:sted}).
 
\paragraph{Round structure.}
In round $r$, $\pi_{\theta_r}$ proposes candidates for search.
The first round uses the base prior alone ($\alpha=0$); in later rounds, the evaluator trained on earlier search outcomes guides the prior through Eq.~\eqref{eq:prior}.
After search, the evaluator is updated on the collected shared-state groups for use in the next round, and policy refinement continues from $\theta_r$ to produce $\theta_{r+1}$.
Improvements in the policy thus become better proposals for the next round's search, which in turn supplies new structured experience for distillation.
 
\paragraph{Reusing earlier experience.}
Current-round search reflects the proposals of the current policy, but under a finite budget it may miss successes found in earlier rounds.
For continuous control, earlier experience is added only for scenes not solved in the current round, and a scene retains its earlier solutions only when the current round produced none, so the same solution is not counted twice.
For executable-plan policies, experience from all rounds is merged and duplicate plans are removed by exact string match, since discrete plans often recur verbatim.
Both rules keep previously solved scenes under supervision without letting repeated solutions dominate it.
 
\paragraph{Deployment.}
The refined policy is deployed by direct execution, without search or evaluator queries, and all main results use this mode.
It measures the improvement transferred into the policy parameters.
Optionally, the evaluator supports best-of-$K$ selection, which samples $K$ proposals from the policy and executes the one with the highest $\qhat$.
Because this mode adds proposal generation and evaluator scoring at every step, we report it separately as additional inference computation rather than as part of the policy improvement.
 
\begin{algorithm}[t]
\caption{StED: Structured Experience Distillation}
\label{alg:sted}
\small
\begin{algorithmic}[1]
\Require initial policy $\pi_{\theta_1}$, rounds $R$, search budget per scene
\State $\alpha\gets 0$ \Comment{no evaluator in round 1}
\For{$r=1,\dots,R$}
  \For{each task $k$ and training scene}
    \State Search with proposals from $\pi_{\theta_r}$ and prior Eq.~\eqref{eq:prior}
    \State Retain $\mathcal{D}^{\mathrm{succ}}_r$ and groups $\{\mathcal{G}_v\}$ \Comment{Sec.~\ref{sec:search}}
  \EndFor
  \State Update $\qhat$ on shared-state groups via Eq.~\eqref{eq:qtraining}; set $\alpha>0$
  \State Merge with earlier-round experience \Comment{Sec.~\ref{sec:iteration}}
  \State Compute $p_v$ for retained nodes via Eqs.~\eqref{eq:advantage}--\eqref{eq:probability}
  \State $\theta_{r+1}\gets$ minimize $\mathcal{L}_{\mathrm{policy}}$ (Eq.~\eqref{eq:policy}) from $\theta_r$
\EndFor
\State \Return $\pi_{\theta_{R+1}}$ \Comment{deployed by direct execution}
\end{algorithmic}
\end{algorithm}

\section{Experiments}
\label{sec:experiments}

\begin{table*}[t]
\centering
\footnotesize
\setlength{\tabcolsep}{1.5pt}
\renewcommand{\arraystretch}{1.15}
\def\rtavg#1#2{\mbox{#1\,{\scriptsize\ensuremath{\pm}\,#2}}}

\caption{\textbf{Policy refinement on RoboTwin 2.0.}
Success rates (\%) over three evaluation runs per checkpoint
on identical scenes. Avg.~SR is reported as mean $\pm$ std;
$+Q$ denotes evaluator-assisted selection.
Best results are bold and second-best underlined.}
\label{tab:main}

\begin{tabularx}{\textwidth}{
    l
    *{11}{>{\centering\arraybackslash}X}
    |>{\columncolor{oursblue}\centering\arraybackslash}p{0.095\textwidth}
}
\toprule
\textbf{Method}
& {\scriptsize\bfseries\shortstack{Handover\\Mic}}
& {\scriptsize\bfseries\shortstack{Lift\\Pot}}
& {\scriptsize\bfseries\shortstack{Move Pill-\\bottle Pad}}
& {\scriptsize\bfseries\shortstack{Place Dual\\Shoes}}
& {\scriptsize\bfseries\shortstack{Place\\Fan}}
& {\scriptsize\bfseries\shortstack{Stamp\\Seal}}
& {\scriptsize\bfseries\shortstack{Turn\\Switch}}
& {\scriptsize\bfseries\shortstack{Bread\\Skillet}}
& {\scriptsize\bfseries\shortstack{Diverse\\Bottles}}
& {\scriptsize\bfseries\shortstack{Place A2B\\Left}}
& {\scriptsize\bfseries\shortstack{Place A2B\\Right}}
& {\scriptsize\bfseries\shortstack{Avg. SR\\(\%) $\uparrow$}} \\
\midrule

Base
& 77.78 & 61.11 & 81.11 & 66.67 & 46.67 & 50.00
& 57.78 & 74.44 & 61.11 & 80.00 & 70.00
& \rtavg{66.06}{0.80} \\
\midrule

SVA
& 76.67 & 58.89 & 74.44 & 70.00 & 56.67 & 61.11
& 54.44 & 66.67 & 58.89 & 84.44 & 74.44
& \rtavg{66.97}{1.21} \\

TACO
& 85.56 & 52.22 & 80.00 & 74.44 & 45.56 & 47.78
& 47.78 & 68.89 & \textbf{84.44} & 85.56 & 72.22
& \rtavg{67.68}{2.58} \\

BID
& 83.33 & 46.67 & 84.44 & 73.33 & \textbf{68.89} & 57.78
& 53.33 & 78.89 & 67.78 & 85.56 & \textbf{90.00}
& \rtavg{71.82}{1.09} \\

RoboMonkey
& 73.33 & 47.78 & 71.11 & 68.89 & 44.44 & 51.11
& \textbf{67.78} & 63.33 & 58.89 & \underline{88.89}
& \underline{80.00}
& \rtavg{65.05}{3.04} \\
\midrule

GRPO
& 74.44 & 58.89 & 77.78 & 71.11 & 56.67 & 61.11
& 56.67 & 73.33 & 65.56 & 85.56 & 67.78
& \rtavg{68.08}{1.72} \\

PPO
& 82.22 & 56.67 & 74.44 & 66.67 & \underline{67.78} & 50.00
& 60.00 & 74.44 & 57.78 & \textbf{94.44} & 75.56
& \rtavg{69.09}{1.89} \\

RECAP
& 62.22 & 40.00 & 64.44 & 62.22 & 44.44 & 26.67
& 60.00 & 65.56 & 51.11 & 85.56 & 60.00
& \rtavg{56.57}{0.70} \\

AWR-FM
& 84.44 & 62.22 & \textbf{92.22} & 68.89 & 50.00
& \underline{63.33} & 55.56 & 75.56 & 58.89 & 84.44 & 75.56
& \rtavg{70.10}{0.97} \\

DSRL
& \underline{90.00} & \underline{63.33} & \underline{86.67}
& \textbf{93.33} & 53.33 & 60.00 & \underline{63.33}
& 70.00 & 80.00 & 86.67 & 63.33
& \rtavg{73.64}{0.00} \\
\midrule

\textbf{StED-R1}
& 83.33 & 50.00 & 75.56 & 73.33 & \underline{67.78} & 46.67
& 48.89 & \underline{82.22} & 80.00 & 82.22 & 74.44
& \rtavg{69.49}{1.56} \\

\textbf{StED-R1 $+Q$}
& 80.00 & 58.89 & 80.00 & 71.11 & 62.22 & 54.44
& 53.33 & 70.00 & 61.11 & 80.00 & 76.67
& \rtavg{67.98}{2.15} \\

\textbf{StED-R2}
& \textbf{93.33} & \textbf{65.56} & \underline{86.67}
& 82.22 & 58.89 & 56.67 & 47.78 & \textbf{83.33}
& \textbf{84.44} & 83.33 & 73.33
& \rtavg{\underline{74.14}}{1.22} \\

\textbf{StED-R2 $+Q$}
& 80.00 & 60.00 & 85.56 & \underline{88.89} & 58.89
& \textbf{64.44} & 61.11 & \textbf{83.33}
& \underline{83.33} & 77.78 & 75.56
& \rtavg{\textbf{74.44}}{1.78} \\

\bottomrule
\end{tabularx}
\end{table*}

\begin{table*}[t]
\centering
\footnotesize
\setlength{\tabcolsep}{0.7pt}
\renewcommand{\arraystretch}{1.15}
\def\ebcell#1#2{\mbox{#1\,{\scriptsize\ensuremath{\pm}\,#2}}}
\caption{\textbf{Policy refinement on EmbodiedBench.} Success rates (\%). Mean $\pm$ std over three inference seeds of a fixed checkpoint on identical scenes. R1--R3 denote rounds 1--3; $+Q$ uses evaluator selection. Best is bold, second-best underlined.}
\label{tab:ebmain}
\begin{tabularx}{\textwidth}{@{}l@{\hspace{4pt}}l*{10}{>{\centering\arraybackslash}X}@{}}
\toprule
 & & \multicolumn{8}{c}{\textbf{Qwen3.5-4B}} & \multicolumn{2}{c}{\textbf{Larger models}} \\
\cmidrule(lr){3-10}\cmidrule(lr){11-12}
 & {\scriptsize\bfseries\mbox{Subset}} & {\scriptsize\bfseries\mbox{Base}} & {\scriptsize\bfseries\mbox{Base\,$+Q$}} & {\scriptsize\bfseries\mbox{StED-R1}} & {\scriptsize\bfseries\mbox{StED-R1\,$+Q$}} & {\scriptsize\bfseries\mbox{StED-R2}} & {\scriptsize\bfseries\mbox{StED-R2\,$+Q$}} & {\scriptsize\bfseries\mbox{StED-R3}} & {\scriptsize\bfseries\mbox{StED-R3\,$+Q$}} & {\scriptsize\bfseries\mbox{Qwen3.5-9B}} & {\scriptsize\bfseries\mbox{Qwen3.5-27B}} \\
\midrule
\multirow{7}{*}{\textbf{Habitat}} & Base & \ebcell{73.7}{10.5} & \ebcell{75.4}{8.0} & \ebcell{\textbf{96.5}}{6.1} & \ebcell{89.5}{0.0} & \ebcell{87.7}{3.0} & \ebcell{91.2}{3.0} & \ebcell{\textbf{96.5}}{3.0} & \ebcell{\underline{93.0}}{8.0} & \ebcell{87.7}{6.1} & \ebcell{\underline{93.0}}{3.0} \\
 & Common & \ebcell{3.5}{3.0} & \ebcell{14.0}{6.1} & \ebcell{28.1}{8.0} & \ebcell{35.1}{6.1} & \ebcell{35.1}{12.2} & \ebcell{42.1}{13.9} & \ebcell{\underline{47.4}}{10.5} & \ebcell{\textbf{49.1}}{8.0} & \ebcell{19.3}{8.0} & \ebcell{24.6}{8.0} \\
 & Instr. & \ebcell{26.3}{5.3} & \ebcell{29.8}{6.1} & \ebcell{49.1}{15.2} & \ebcell{47.4}{5.3} & \ebcell{54.4}{11.0} & \ebcell{45.6}{3.0} & \ebcell{52.6}{5.3} & \ebcell{47.4}{5.3} & \ebcell{\underline{57.9}}{5.3} & \ebcell{\textbf{59.7}}{12.2} \\
 & Spatial & \ebcell{49.1}{6.1} & \ebcell{54.4}{6.1} & \ebcell{54.4}{3.0} & \ebcell{50.9}{3.0} & \ebcell{\underline{57.9}}{5.3} & \ebcell{\textbf{59.7}}{3.0} & \ebcell{\textbf{59.7}}{3.0} & \ebcell{\underline{57.9}}{5.3} & \ebcell{56.1}{6.1} & \ebcell{54.4}{6.1} \\
 & Visual & \ebcell{31.6}{0.0} & \ebcell{35.1}{3.0} & \ebcell{45.6}{3.0} & \ebcell{42.1}{5.3} & \ebcell{\underline{49.1}}{11.0} & \ebcell{47.4}{5.3} & \ebcell{\textbf{52.6}}{10.5} & \ebcell{43.9}{8.0} & \ebcell{24.6}{11.0} & \ebcell{45.6}{3.0} \\
 & Long & \ebcell{28.1}{6.1} & \ebcell{31.6}{5.3} & \ebcell{54.4}{16.1} & \ebcell{49.1}{12.2} & \ebcell{56.1}{3.0} & \ebcell{54.4}{3.0} & \ebcell{\textbf{66.7}}{6.1} & \ebcell{\underline{57.9}}{5.3} & \ebcell{35.1}{6.1} & \ebcell{\underline{57.9}}{5.3} \\
\rowcolor{oursblue}
\cellcolor{white} & \textbf{Avg.} & \ebcell{35.4}{1.8} & \ebcell{40.1}{1.3} & \ebcell{54.7}{4.0} & \ebcell{52.3}{3.6} & \ebcell{56.7}{2.8} & \ebcell{56.7}{1.3} & \ebcell{\textbf{62.6}}{3.7} & \ebcell{\underline{58.2}}{1.3} & \ebcell{46.8}{5.3} & \ebcell{55.9}{1.8} \\
\midrule
\multirow{6}{*}{\textbf{Nav.}} & Base
 & \ebcell{34.7}{6.4}
 & \ebcell{43.1}{2.4}
 & \ebcell{\textbf{56.9}}{8.7}
 & \ebcell{\underline{55.6}}{4.8}
 & \ebcell{45.8}{4.2}
 & \ebcell{52.8}{10.5}
 & \ebcell{40.3}{8.7}
 & \ebcell{43.1}{2.4}
 & \ebcell{54.2}{4.2}
 & \ebcell{54.2}{4.2} \\

 & Common
 & \ebcell{41.7}{7.2}
 & \ebcell{51.4}{2.4}
 & \ebcell{43.1}{4.8}
 & \ebcell{52.8}{2.4}
 & \ebcell{48.6}{2.4}
 & \ebcell{\textbf{56.9}}{2.4}
 & \ebcell{\underline{54.2}}{4.2}
 & \ebcell{50.0}{11.0}
 & \ebcell{45.8}{4.2}
 & \ebcell{50.0}{8.3} \\

 & Instr.
 & \ebcell{37.5}{7.2}
 & \ebcell{40.3}{6.4}
 & \ebcell{40.3}{4.8}
 & \ebcell{\underline{52.8}}{6.4}
 & \ebcell{44.4}{9.6}
 & \ebcell{\textbf{54.2}}{4.2}
 & \ebcell{\underline{52.8}}{13.4}
 & \ebcell{48.6}{4.8}
 & \ebcell{43.1}{2.4}
 & \ebcell{43.1}{6.4} \\

 & Visual
 & \ebcell{33.3}{7.2}
 & \ebcell{45.8}{11.0}
 & \ebcell{36.1}{13.4}
 & \ebcell{\underline{48.6}}{6.4}
 & \ebcell{34.7}{2.4}
 & \ebcell{43.1}{4.8}
 & \ebcell{47.2}{8.7}
 & \ebcell{\textbf{50.0}}{0.0}
 & \ebcell{30.6}{8.7}
 & \ebcell{47.2}{2.4} \\

 & Long
 & \ebcell{12.5}{11.0}
 & \ebcell{25.0}{8.3}
 & \ebcell{11.1}{6.4}
 & \ebcell{18.1}{6.4}
 & \ebcell{22.2}{2.4}
 & \ebcell{38.9}{10.5}
 & \ebcell{\underline{45.8}}{0.0}
 & \ebcell{43.1}{6.4}
 & \ebcell{\textbf{47.2}}{4.8}
 & \ebcell{37.5}{4.2} \\

\rowcolor{oursblue}
\cellcolor{white} & \textbf{Avg.}
 & \ebcell{31.9}{2.4}
 & \ebcell{41.1}{4.3}
 & \ebcell{37.5}{0.0}
 & \ebcell{45.6}{2.7}
 & \ebcell{39.2}{0.8}
 & \ebcell{\textbf{49.2}}{4.4}
 & \ebcell{\underline{48.1}}{2.7}
 & \ebcell{46.9}{2.6}
 & \ebcell{44.2}{1.7}
 & \ebcell{46.4}{2.6} \\
\bottomrule
\end{tabularx}
\end{table*}

We evaluate StED across continuous-control manipulation, discrete executable-plan benchmarks, and physical robot tasks to test three hypotheses: (1) distilling structured search experience progressively improves direct policy execution without test-time search or evaluation; (2) behavioral diversity, $Q$-weighted node supervision, and evaluator-guided search jointly support improvement across rounds; and (3) these gains extend to physical execution.

\subsection{Experimental Setup}
\label{sec:exp_setup}
\noindent\textbf{Benchmarks and policies.} 
We evaluate continuous bimanual control with $\pi_{0.5}$~\cite{physicalintelligence2025pi05} across 11 RoboTwin 2.0 tasks (30 held-out scenes per task; 330 trials per seed) and discrete planning with Qwen3.5-4B~\cite{qwen2026qwen35} on EmbodiedBench across EB-Habitat (six subsets) and EB-Navigation (five subsets) using disjoint held-out splits (details in Appendix~\ref{sec:supp_protocol}). All results report mean $\pm$ std capturing inference stochasticity.

\noindent\textbf{Comparisons.} We compare against test-time scaling (SVA~\cite{xie2026sva}, TACO~\cite{yang2025taco}, BID~\cite{liu2025bid}, RoboMonkey~\cite{kwok2025robomonkey}) and post-training baselines (GRPO~\cite{shao2024deepseekmath}, PPO~\cite{schulman2017ppo}, RECAP~\cite{physicalintelligence2025pistar06}, AWR-FM~\cite{peng2019awr}, DSRL~\cite{wagenmaker2025dsrl}) on RoboTwin 2.0, and against larger unrefined models (Qwen3.5-9B/27B) and $\text{Base}+Q$ on EmbodiedBench. All methods share identical initial checkpoints, training scenes, evaluation protocols, rollout counts, gradient updates, and effective batch sizes (details in Appendices~\ref{sec:supp_search} and~\ref{sec:supp_policy}).

\subsection{Main Results}

\begin{figure}[t]
\centering
\includegraphics[width=\linewidth]{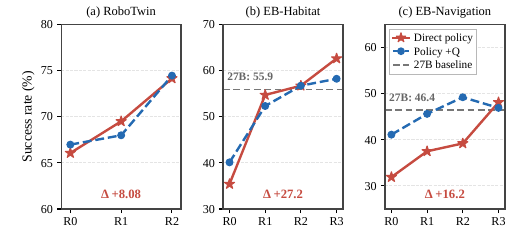}
\caption{\textbf{Recursive policy improvement.}
$\Delta$ denotes direct-policy gain over R0.}
\label{fig:iterations}
\end{figure}

\noindent\textbf{Continuous manipulation (RoboTwin 2.0).} 
StED progressively strengthens direct policy execution across rounds, raising average success from 66.06\% to 69.49\% in round 1 and \textbf{74.14\%} (\textbf{+8.08}) in round 2 (Table~\ref{tab:main}). Without test-time search or evaluator scoring, the round-2 policy surpasses all test-time scaling baselines (e.g., BID) and post-training methods (e.g., PPO, AWR-FM, and DSRL). Substantial improvements on Pick Diverse Bottles (+23.33) and Place Dual Shoes (+15.55) demonstrate stronger grasping and bimanual coordination internalized into the policy parameters.

\noindent\textbf{Executable-action planning (EmbodiedBench).} 
On EB-Habitat, three rounds of refinement improve the 4B policy from 35.4\% to \textbf{62.6\%} (\textbf{+27.2}), outperforming the unrefined 9B and 27B models under direct execution (Table~\ref{tab:ebmain}). The largest gains occur in Common Sense (+43.9), Long Horizon (+38.6), and Complex Instruction (+26.3), showing that distilled search plans strengthen multi-step reasoning beyond basic task completion. On EB-Navigation, direct-policy success rises from 31.9\% to \textbf{48.1\%} (\textbf{+16.2}) in round 3, similarly surpassing both the 9B and 27B baselines.

\noindent\textbf{Recursive improvement.} 
Across all benchmarks, StED drives monotonic multi-round gains in direct execution (Fig.~\ref{fig:iterations}). Rather than relying on deployment-time scoring, StED progressively distills search-derived behaviors and action values into the policy parameters, allowing direct execution to close the gap with—and eventually match or exceed—evaluator-assisted execution ($+Q$) while supplying stronger proposals for subsequent search.

\subsection{Component Ablations}
While Sec.~\ref{sec:pre_study} isolates the individual learning effects of cross-trajectory coverage and within-state value weighting, Table~\ref{tab:ablation} ablates the three system components of StED—tree-search collection, $Q$-weighted node supervision, and evaluator-guided search—across two refinement rounds on RoboTwin 2.0 under direct execution.

\noindent\textbf{Tree-search collection (w/o MCTS).}
Replacing MCTS with independent policy rollouts under a matched interaction budget gives a marginal gain in round 1 (66.36\%) and then falls below the base policy in round 2 (63.33\% vs.\ 66.06\%), widening the gap to StED from 3.13 to 10.81 points.
Independent rollouts rarely revisit a state with alternative actions, so they provide no within-state comparisons and concentrate on the policy's dominant behaviors.
Each round then reinforces these behaviors rather than expanding them, whereas tree search continues to uncover new successful continuations (Sec.~\ref{sec:searchanalysis}).

\noindent\textbf{Within-state supervision (w/o $\mathcal{L}_{\mathrm{tree}}$).}
Retaining MCTS collection but training only on its successful trajectories ($\lambda=0$) reaches 66.87\% ($-2.62$) in round 1 and 71.82\% ($-2.32$) in round 2.
This variant still benefits from cross-trajectory structure, exceeding rollout-only collection by 8.49 points in round 2, while the remaining gap to StED reflects the contribution of within-state supervision.

\noindent\textbf{Search-prior guidance (w/o evaluator guidance).}
Starting from the same round-1 checkpoint (69.49\%), we disable $\qhat$ only during round-2 collection ($\alpha=0$).
The round-2 gain then shrinks from $+4.65$ to $+0.61$ points (74.14\% vs.\ 70.10\%), showing that the evaluator matters not only for optional deployment-time selection but also for directing the finite search budget toward informative branches.

\begin{table}[t]
\centering
\small
\setlength{\tabcolsep}{4pt}
\renewcommand{\arraystretch}{1.12}

\caption{\textbf{Component ablations on RoboTwin.}
Direct-policy success rates (\%) across rounds.}
\label{tab:ablation}

\begin{tabularx}{\linewidth}{Xcc}
\toprule
Variant & R1 & R2 \\
\midrule
w/o MCTS
& $66.36 \pm 0.80$
& $63.33 \pm 1.09$ \\

w/o $\mathcal{L}_{\mathrm{tree}}$
& $\underline{66.87} \pm 2.43$
& $\underline{71.82} \pm 1.05$ \\

w/o evaluator guidance
& $\mathbf{69.49 \pm 1.56}$
& $70.10 \pm 3.04$ \\

\midrule
\rowcolor{oursblue}
\textbf{StED}
& $\mathbf{69.49 \pm 1.56}$
& $\mathbf{74.14 \pm 1.22}$ \\
\bottomrule
\end{tabularx}
\end{table}

\subsection{Experience Acquisition Analysis}
\label{sec:searchanalysis}

\begin{figure}[t]
\centering
\includegraphics[width=\linewidth]{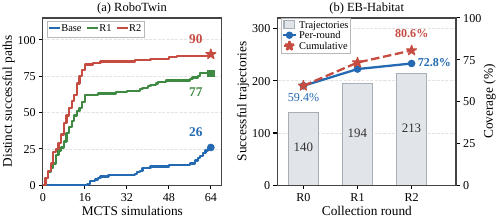}
\caption{\textbf{Recursive expansion of experience acquisition.} \textbf{(a)} Distinct successful paths discovered within 64 MCTS simulations across 22 challenging RoboTwin 2.0 states. \textbf{(b)} Successful trajectory counts and solved-scene coverage across collection rounds on EB-Habitat.}
\label{fig:analysis}
\end{figure}

\noindent\textbf{Expanding behavioral coverage across rounds.}
Policy refinement and $Q$-guided search form a mutually reinforcing loop that progressively expands the training frontier (Fig.~\ref{fig:analysis}). 
On EB-Habitat (Fig.~\ref{fig:analysis}b), progressing from R0 to R2 raises per-round solved-scene coverage from 59.4\% to 72.8\% and grows successful trajectories from 140 to 213. 
Crucially, cumulative coverage climbs from 59.4\% to \textbf{80.6\%} (145/180 scenes), confirming that later rounds actively unlock previously unsolved states rather than repeating known solutions. 
Similarly, on the 22 challenging RoboTwin 2.0 states (Fig.~\ref{fig:analysis}a), discovered successful paths expand from 26 (base) to 77 (R1) and 90 (R2), supplying increasingly rich multimodal supervision for subsequent distillation.

\subsection{Real-Robot and Cross-Platform Evaluation}
\label{sec:real}

\begin{table}[t]
\centering
\footnotesize
\setlength{\tabcolsep}{4pt}
\renewcommand{\arraystretch}{1.12}

\caption{\textbf{Real-robot manipulation.}
Success rates and successful trials [successes/total],
with 30 trials per task.}
\label{tab:realmain}

\begin{tabularx}{\columnwidth}{Xcc}
\toprule
\textbf{Task} & \textbf{Base} & \textbf{StED} \\
\midrule

Click bell
& 6.7\% [2/30]
& \textbf{23.3\% [7/30]} \\

Move pillbottle pad
& 43.3\% [13/30]
& \textbf{63.3\% [19/30]} \\

Pick dual bottles
& 53.3\% [16/30]
& \textbf{70.0\% [21/30]} \\

Place mouse pad
& 43.3\% [13/30]
& \textbf{80.0\% [24/30]} \\

Press stapler
& 40.0\% [12/30]
& \textbf{53.3\% [16/30]} \\

Shake bottle
& 43.3\% [13/30]
& \textbf{56.7\% [17/30]} \\

\midrule
\rowcolor{oursblue}
\textbf{Overall}
& 38.3\% [69/180]
& \textbf{57.8\% [104/180]} \\

\bottomrule
\end{tabularx}
\end{table}

\begin{figure}[t]
\centering
\includegraphics[width=\linewidth]{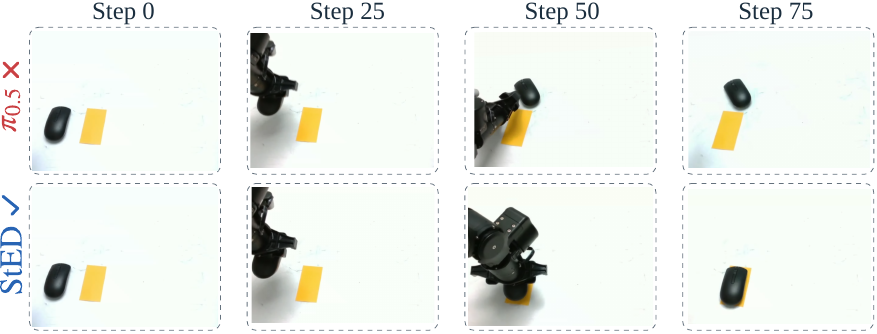}
\caption{\textbf{Real-world \textit{Place mouse pad} case at matched execution steps.} While the base $\pi_{0.5}$ policy misses the target pad, StED completes the placement accurately through direct policy execution.}
\label{fig:real}
\end{figure}

\noindent\textbf{Real-robot manipulation.}
We evaluate physical transfer on an AgileX PiPER-X dual-arm robot across six manipulation tasks, with 30 trials per task under matched initializations (Table~\ref{tab:realmain}).
Through direct policy execution, StED improves overall success from 38.3\% (69/180) to \textbf{57.8\%} (104/180), a gain of \textbf{19.5 percentage points}, outperforming the base $\pi_{0.5}$ policy on all six tasks.
The largest gains occur on \textit{Place mouse pad} (+36.7 percentage points) and \textit{Move pillbottle pad} (+20.0 percentage points).
Figure~\ref{fig:real} presents representative execution sequences.
Hardware setup, task protocols, and real-robot adaptation protocols are detailed in Appendix~\ref{sec:supp_real}.

\noindent\textbf{Additional adaptation studies.}
We further examine native supervised adaptation on Panda manipulation tasks in ManiSkill~\cite{tao2024maniskill3}, confirming compatibility with distinct embodiments and observation interfaces; setups and results appear in Appendix~\ref{sec:supp_extended}.

\section{Conclusions, Limitations, and Future Work}
\label{sec:conclusion}
We investigate how experience structure supports recursive VLA self-improvement.
Guided by diagnostic experiments, StED distills this structure into policy supervision that captures behavioral alternatives and their relative action values.
Across RoboTwin, EmbodiedBench, and real-robot manipulation, StED improves direct policy execution without test-time search or evaluator scoring.
Three refinement rounds raise Qwen3.5-4B's success on EB-Habitat from 35.4\% to 62.6\%, surpassing the unrefined 27B model.

The current acquisition implementation uses simulator state restoration for offline search, and finite search budgets can leave rare successful behaviors underexplored or produce noisy action-value estimates.
Future work will investigate acquiring structured supervision through learned dynamics and real-world interaction, alongside evaluation methods that account for return uncertainty.
Scaling to longer-horizon tasks and broader embodiments would further assess StED's generality.

{\small
\bibliographystyle{ieeenat_fullname}
\bibliography{main}
}

\clearpage
\appendix
\twocolumn[
  \centering
  \Large
  \textbf{\thetitle}\\
  \vspace{0.5em}Appendix \\
  \vspace{1.0em}
]
\setcounter{figure}{0}
\setcounter{table}{0}
\setcounter{equation}{0}
\renewcommand{\thefigure}{S\arabic{figure}}
\renewcommand{\theHfigure}{S\arabic{figure}}
\renewcommand{\thetable}{S\arabic{table}}
\renewcommand{\theHtable}{S\arabic{table}}
\renewcommand{\theequation}{S\arabic{equation}}
\renewcommand{\theHequation}{S\arabic{equation}}
\renewcommand{\theHsection}{A.\arabic{section}}
\noindent This appendix provides benchmark and evaluation protocols (Appendix~\ref{sec:supp_protocol}), data construction details (Appendix~\ref{sec:supp_search}), training configurations (Appendix~\ref{sec:supp_policy}), diagnostic study configurations (Appendix~\ref{sec:supp_diagnostics}), extended quantitative results (Appendix~\ref{sec:supp_extended}), and real-robot adaptation and qualitative evaluations (Appendix~\ref{sec:supp_real}).\par\smallskip
\section{Benchmarks and Evaluation Protocols}
\label{sec:supp_protocol}
\subsection{Benchmarks}
Our simulation experiments use EmbodiedBench for executable planning and RoboTwin 2.0 for main continuous action control; Table~\ref{tab:supp_benchmark_coverage} also indexes the ManiSkill 3 cross-platform adaptation study reported separately in Appendix~\ref{sec:supp_extended}.

\paragraph{EmbodiedBench.}
We use two EmbodiedBench suites~\cite{yang2025embodiedbench}. \textbf{EB-Habitat} is a household rearrangement benchmark built on Habitat. The agent receives a first-person RGB observation and a language instruction, and executes skills such as navigation, pick, place, open, and close. We evaluate all six subsets: Base, Common Sense, Complex Instruction, Spatial Relationship, Visual Appearance, and Long Horizon, with a maximum episode length of thirty environment actions. \textbf{EB-Navigation} is an object-goal navigation benchmark built on AI2-THOR. Its eight primitive actions are move forward, backward, right, and left; rotate right and left; and look up and down. We evaluate the same subsets except Spatial Relationship, with a maximum episode length of twenty actions. Success requires reaching within 1\,m horizontally of the target position.

\paragraph{RoboTwin continuous control.}
We evaluate $\pi_{0.5}$~\cite{physicalintelligence2025pi05} on eleven RoboTwin 2.0~\cite{chen2025robotwin2} tasks covering single-arm and bimanual manipulation. Success follows the simulator's task-specific predicate. Table~\ref{tab:supp_robotwin_full} reports the complete task set and results.

\begin{table}[!htbp]
\centering\small\setlength{\tabcolsep}{3pt}
\caption{\textbf{Simulation benchmark coverage.}}
\label{tab:supp_benchmark_coverage}
\begin{tabularx}{\linewidth}{@{}lXr@{}}
\toprule
Benchmark & Action interface & Tasks / subsets\\
\midrule
EB-Habitat & Executable skills & 6 subsets\\
EB-Navigation & 8 primitive actions & 5 subsets\\
RoboTwin 2.0 & Continuous chunks & 11 tasks\\
ManiSkill 3 & Continuous chunks & 4 tasks\\
\bottomrule
\end{tabularx}
\end{table}

\subsection{Evaluation Protocol and Inference}
\paragraph{Evaluation scenes.}
RoboTwin uses thirty held-out scenes per task (330 trials per repetition); EB-Habitat uses nineteen held-out episodes per subset (114 total) and EB-Navigation twenty-four (120 total). Each repetition restores the same scenes and agent initializations.

\paragraph{Repeated evaluation.}
We evaluate each fixed checkpoint three times on identical scenes with different inference seeds: RoboTwin repeats vary flow noise, and EmbodiedBench repeats vary token sampling. Averaging task or subset success rates within a repetition gives one aggregate score, so we report the mean and sample standard deviation of the three aggregate scores; task/subset standard deviations come from their own three scores. Table~\ref{tab:supp_robotwin_full} reports the complete RoboTwin task-level statistics. Single-run diagnostics and collection-time analyses specify their own scene counts.

\paragraph{Policy inputs and prompting.}
On RoboTwin, $\pi_{0.5}$ takes a head-camera image, two wrist-camera images, proprioception, and the instruction, and predicts continuous joint-action chunks. EmbodiedBench uses Qwen3.5-4B~\cite{qwen2026qwen35} with one $500\times500$ first-person RGB image, the instruction, and action--feedback history; the navigation camera has a $100^\circ$ field of view, Habitat prompts carry five textual demonstrations and navigation prompts three, and both list the available actions and execution guidelines. Outputs contain a visual-state description, progress reflection, language plan, and executable plan. We use Habitat-Sim/Lab~0.3.0 and AI2-THOR~5.0.0.

\paragraph{Execution modes.}
Action chunks use 10 denoising steps. RoboTwin direct execution samples one chunk, and $+Q$ follows the best-of-$K$ rule (Sec.~\ref{sec:iteration}): it samples eight proposals from the same checkpoint on the same scenes and executes the one with the highest $\widehat Q_\phi$; the selected prefix runs before replanning, stopping early on success or episode termination. 
On EmbodiedBench, all models (including Base and Qwen3.5-9B/27B) use the same direct-execution decoding rule: sample 8 plans per decision and execute the most frequent one. This majority vote uses no evaluator, value estimate, or simulator lookahead, so it differs from the evaluator-based best-of-$K$ selection ($+Q$) in Sec.~\ref{sec:iteration}.
Both EmbodiedBench environments use token temperature 1.0 and the default top-$p$ setting; plans execute until completion, an invalid action, or episode termination, then replanning, and Habitat also terminates after ten invalid actions. Neither mode uses simulator lookahead during evaluation. 
Table~\ref{tab:supp_inference} gives the inference settings.

\begin{table}[!ht]
\centering\small\setlength{\tabcolsep}{3pt}
\caption{\textbf{Policy inference settings.} Execution horizon is the maximum executed prefix length per decision.}
\label{tab:supp_inference}
\begin{tabularx}{\linewidth}{@{}>{\raggedright\arraybackslash}Xcccc@{}}
\toprule
Setting & RoboTwin & EB-Nav & EB-Hab & ManiSkill\\
\midrule
Candidates (direct) & 1 & 8 & 8 & 1\\
Candidates ($+Q$) & 8 & 8 & 8 & ---\\
Execution horizon & 50 & 6 & 10 & 16\\
Token temperature & --- & 1.0 & 1.0 & ---\\
Max. tokens / \mbox{proposal} & --- & 4,096 & 4,096 & ---\\
Inference seeds & 3 & 3 & 3 & 3\\
\bottomrule
\end{tabularx}
\end{table}

\FloatBarrier
\subsection{Policy input and output examples}
\label{sec:supp_eb_prompt}
\begin{interfacebox}[breakable=false,before skip=5pt,after skip=5pt,left=4pt,right=4pt,top=3pt,bottom=3pt,fonttitle=\footnotesize]{EmbodiedBench input and selected plan}
\footnotesize\raggedright
\textbf{Example:} Qwen3.5-4B on EB-Navigation.\par
\textbf{Prompt structure:} action vocabulary and rules, demonstrations, observation, instruction, and action--feedback history.\par
\noindent\begin{minipage}[c]{0.28\linewidth}
\centering\includegraphics[width=\linewidth]{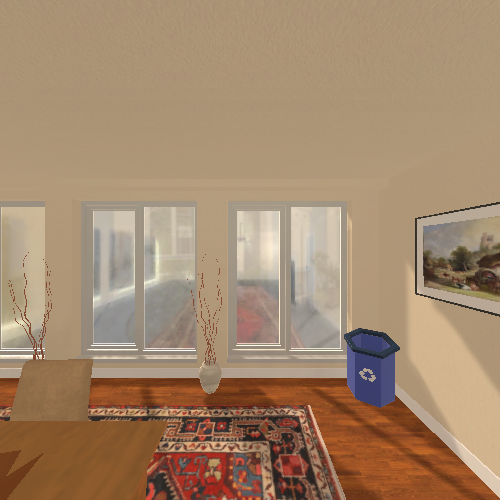}\par
{\scriptsize First-person RGB observation}
\end{minipage}\hfill
\begin{minipage}[c]{0.68\linewidth}
\textbf{Instruction:} Navigate to the GarbageCan in the room and be as close as possible to it.
\end{minipage}\par
\vspace{4pt}
\textbf{Selected output (abridged):}\par
{\setlength{\tabcolsep}{2pt}%
\begin{tabularx}{\linewidth}{@{}>{\bfseries\raggedright\arraybackslash}p{2.1cm}X@{}}
Visual state & A blue GarbageCan is visible on the floor to the right.\\
Reflection & Target visible forward-right.\\
Language plan & Move forward, then rightward.\\
Executable plan & \texttt{0: Move forward by 0.25; 2: Move rightward by 0.25.}
\end{tabularx}}
\end{interfacebox}

\begin{interfacebox}[breakable=false,before skip=5pt,after skip=5pt,left=4pt,right=4pt,top=3pt,bottom=3pt,fonttitle=\footnotesize]{RoboTwin input and continuous action output}
\footnotesize\raggedright
\textbf{Example:} $\pi_{0.5}$ on Place Dual Shoes.\par
\noindent\begin{minipage}[t]{0.31\linewidth}\centering
\includegraphics[width=\linewidth]{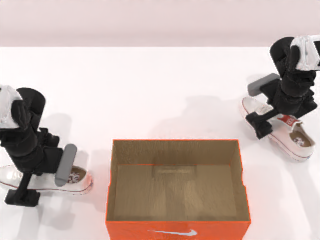}\par
{\scriptsize Head camera}
\end{minipage}\hfill
\begin{minipage}[t]{0.31\linewidth}\centering
\includegraphics[width=\linewidth]{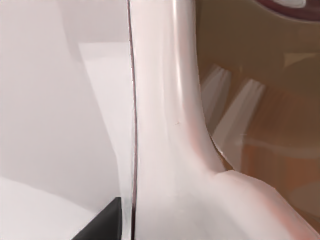}\par
{\scriptsize Left wrist}
\end{minipage}\hfill
\begin{minipage}[t]{0.31\linewidth}\centering
\includegraphics[width=\linewidth]{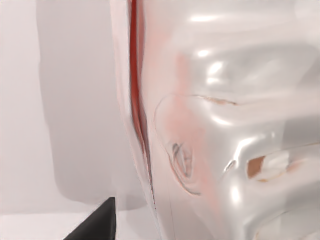}\par
{\scriptsize Right wrist}
\end{minipage}\par\smallskip
\textbf{Instruction:} Move a pair of the lace-up canvas shoe into the orange cardboard shoe-box, left tips first.\par
\textbf{Proprioception:} A 14-D joint/gripper state, with six joint values and one gripper value for each arm.\par
\textbf{Policy output:} A continuous chunk $A_t\in\mathbb{R}^{50\times14}$ with 50 action steps. At step $h$, the 14 values are ordered left arm then right arm:
$a_{t+h}=[q^{L}_{1:6},\,g^{L},\,q^{R}_{1:6},\,g^{R}]$, for $h=0,\ldots,49$.\par
\textbf{Execution:} The selected chunk provides up to 50 control steps before replanning; execution stops earlier if the task succeeds or the episode terminates.
\end{interfacebox}

\begin{interfacebox}[breakable=false,before skip=5pt,after skip=5pt,left=4pt,right=4pt,top=3pt,bottom=3pt,fonttitle=\footnotesize]{ManiSkill input and continuous action output}
\footnotesize\raggedright
\textbf{Example:} DM0.5 on PlaceSphere-v1.\par
\smallskip
\noindent\hspace*{\fill}%
\begin{minipage}[t]{3.0cm}\centering
\includegraphics[width=2.7cm]{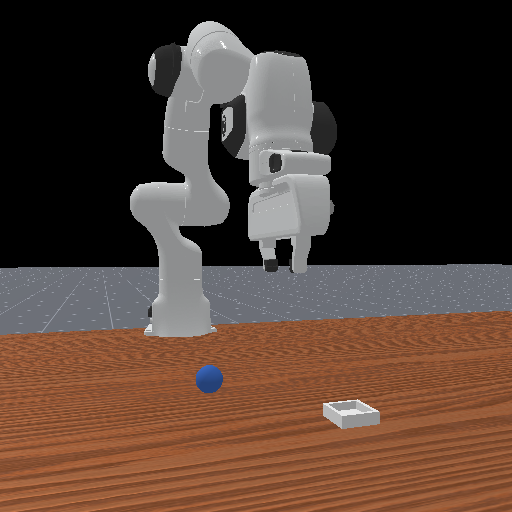}\par
{\scriptsize Head camera}
\end{minipage}\hspace{0.35cm}%
\begin{minipage}[t]{3.0cm}\centering
\includegraphics[width=2.7cm]{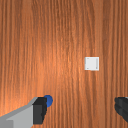}\par
{\scriptsize Right wrist}
\end{minipage}\hspace*{\fill}\par\smallskip
\textbf{Instruction:} Pick up the ball and place it in the target position.\par
\textbf{Proprioception:} Seven joint positions and the summed gripper opening (8-D).\par
\textbf{Policy output:} A continuous chunk $A_t\in\mathbb{R}^{32\times8}$ with 32 action steps. Each step contains seven absolute joint targets followed by one gripper command:
$a_{t+h}=[q_{1:7},\,g]$, for $h=0,\ldots,31$.\par
\textbf{Execution:} The first 16 steps are applied before replanning from a new observation. Each chunk is generated with 10 flow-denoising steps.
\end{interfacebox}

\FloatBarrier
\section{Data Construction}
\label{sec:supp_search}
\subsection{Collection settings}
Table~\ref{tab:supp_search_settings} gives the collection settings for RoboTwin and the two EmbodiedBench suites; its ManiSkill column indexes the separate study in Appendix~\ref{sec:supp_extended}. RoboTwin evaluator-guided collection uses $\alpha=0.5$ and $T_Q=1.0$. The EB-Habitat exploration study analyzes pure PUCT exploration across $c_{\rm puct}\in\{1,2,4,8\}$ (Appendix~\ref{sec:supp_puct}).

\begin{table}[!htbp]
\centering\small\setlength{\tabcolsep}{2.5pt}
\caption{\textbf{MCTS collection settings.} Root quota specifies the minimum visits per root candidate.}
\label{tab:supp_search_settings}
\begin{tabularx}{\linewidth}{@{}Xcccc@{}}
\toprule
Parameter & RoboTwin & EB-Hab & EB-Nav & ManiSkill\\
\midrule
Simulations $B$ & 64 & 16 & 16 & 48\\
Candidates $K$ & 12 & 8 & 8 & 8\\
Search depth $D$ & 8 & 10 & 10 & 10\\
PUCT $c_{\rm puct}$ & 1.5 & 4.0 & 4.0 & 1.5\\
Discount $\gamma$ & 0.99 & 0.98 & 0.98 & 0.99\\
Root quota & 1 & 1 & 1 & 1\\
\bottomrule
\end{tabularx}
\vspace{-6pt}
\end{table}

\subsection{Collection Budget and Interaction Cost}
\label{sec:supp_collection_budget}
\begin{table*}[!t]
\centering\small\setlength{\tabcolsep}{4pt}
\renewcommand{\arraystretch}{1.06}
\caption{\textbf{RoboTwin environment interaction costs and direct-policy performance.} Attempts denote complete rollouts for baselines and MCTS simulations for StED, which are not computationally equivalent. Environment control steps count actual simulator execution, accounting for intermediate-state restoration and transition caching. Mean success rates correspond to the direct-policy checkpoints reported in Table~\ref{tab:main}; standard deviations are available in Tables~\ref{tab:main} and~\ref{tab:supp_robotwin_full}. StED round-2 steps are incremental, whereas the total row reports cumulative interaction costs and final policy performance. RECAP and AWR-FM share the same rollout dataset. Bold indicates the lowest cumulative environment interaction cost and the highest final direct-policy success rate among complete methods.}
\label{tab:supp_collection_budgets}
\begin{tabularx}{\textwidth}{@{}p{0.20\textwidth}*{6}{>{\centering\arraybackslash}X}@{}}
\toprule
Method & \shortstack{Initials\\per task} & \shortstack{Attempts\\per initial} & \shortstack{Mean steps\\per attempt} & \shortstack{Steps/task\\($10^6$)} & \shortstack{Total steps\\($10^6$) $\downarrow$} & \shortstack{Avg. SR\\(\%) $\uparrow$}\\
\midrule
GRPO & 40 & 128 & 250 & 1.28 & 14.1 & 68.08\\
PPO & 40 & 128 & 326 & 1.67 & 18.4 & 69.09\\
RECAP & 40 & 128 & 229 & 1.17 & 12.9 & 56.57\\
AWR-FM & 40 & 128 & 229 & 1.17 & 12.9 & 70.10\\
DSRL & 40 & 128 & 438 & 2.24 & 24.6 & 73.64\\
\midrule
StED (round 1) & 40 & 64 & 85.7 & 0.219 & 2.41 & 69.49\\
StED (round 2) & 40 & 64 & 75.1 & 0.192 & 2.11 & ---\\
StED (total) & 40 & $2\times64$ & 80.4 & 0.412 & \textbf{4.53} & \textbf{74.14}\\
\bottomrule
\end{tabularx}
\end{table*}

\paragraph{Collection budget definition.}
RoboTwin comparisons use 40 training initial states per task and 128 cumulative collection attempts per initial state. StED allocates this budget across two refinement rounds, with 64 MCTS simulations per initial state in each round, whereas rollout-based baselines perform 128 complete forward rollouts per initial state. Each rollout terminates upon task completion, environment termination, or the episode limit. This yields 5,120 nominal collection attempts per task and 56,320 across all eleven tasks. RECAP and AWR-FM are trained off-policy on the same rollout dataset and thus share its data-acquisition cost. Because MCTS simulations and complete rollouts involve different environment execution patterns, their attempt counts should not be interpreted as equivalent interaction or computational costs. Table~\ref{tab:supp_collection_budgets} reports the resulting control-step counts alongside direct-policy success rates.

StED uses $2.41\times10^6$ and $2.11\times10^6$ environment control steps during the first and second search rounds, respectively, totaling $4.53\times10^6$. Its reduced interaction cost stems in large part from simulator state restoration and cached state--action transitions. Search branches resume from saved intermediate states, while revisiting an expanded edge reuses its cached successor node. Only previously unexecuted edges require new environment actions, avoiding repeated execution of shared trajectory prefixes. Table~\ref{tab:supp_task_search_steps} gives the per-task breakdown: across the 440 search trees per round ($28,160$ simulations), tree traversals visit $114,100$ logical chunks in round~1 and $109,529$ in round~2, of which $63,861$ ($56.0\%$) and $65,262$ ($59.6\%$) reuse cached transitions, leaving only $50,239$ and $44,267$ newly executed edges ($48.02$ and $47.78$ mean executed control steps per new 50-step chunk due to early termination on task success).

\paragraph{Comparison protocol.}
The collection protocol described above clarifies the budget controls summarized in Sec.~\ref{sec:exp_setup}: collection attempts are matched in number, but not in computational cost. Policy optimization is separately standardized to 20,000 optimizer updates with a global batch size of 32, with StED allocating 10,000 updates to each refinement round (Appendix~\ref{sec:supp_training_settings}). To compare environment interaction efficiency, Table~\ref{tab:supp_collection_budgets} reports executed environment control steps alongside direct-policy success rates. StED requires only $4.53\times10^6$ control steps, compared with $12.9\times10^6$--$24.6\times10^6$ for the post-training baselines, representing 2.8--5.4$\times$ fewer executed environment control steps. Despite this substantially lower interaction cost, StED achieves a competitive direct-policy success rate of 74.14\%, compared with 56.57\%--73.64\% for the baselines. These results demonstrate the environment-interaction efficiency of structured experience acquisition without assuming equivalent computational costs across different collection procedures.

\paragraph{Policy proposal cost and computational scope.}
Environment control steps do not capture the full computational cost of StED, which additionally involves candidate proposal generation, evaluator inference and training, and tree-search operations during data collection. To quantify proposal overhead, we count action-chunk generations during RoboTwin data collection. For rollout-based baselines, these counts are reconstructed from per-episode execution lengths using $\sum_e \lceil T_e/50\rceil$, assuming one policy-generated chunk per 50-step segment without additional replanning or discarded proposals. The resulting counts are 275,326 for RECAP/AWR-FM, 289,344 for GRPO, 375,096 for PPO, and 493,695 for DSRL. Across two search rounds, StED generates 1,015,080 candidate action chunks (519,504 in round~1 and 495,576 in round~2), with up to $K=12$ proposals generated at expanded search nodes. This corresponds to approximately 2.1--3.7 times as many generated action chunks as the rollout-based baselines, while requiring 2.8--5.4 times fewer executed environment control steps. These counts characterize proposal volume rather than total computational cost, which additionally depends on model architecture, denoising operations, batching, and auxiliary computation. At deployment, the refined StED policy executes directly without test-time search or evaluator scoring.

\begin{table*}[!t]
\centering\small\setlength{\tabcolsep}{4pt}
\renewcommand{\arraystretch}{1.06}
\caption{\textbf{Per-task RoboTwin search steps and tree-edge cache reuse.} Each task uses 40 training initial states and 64 MCTS simulations per initial (2,560 simulations per task; 28,160 total per round). Logical chunks count all traversed tree-path chunks across simulations; new edges count newly executed 50-step action chunks, while the remaining traversals reuse cached state--action transitions without environment execution.}
\label{tab:supp_task_search_steps}
\begin{tabularx}{\textwidth}{@{}p{0.20\textwidth}*{4}{>{\raggedleft\arraybackslash}X}@{\hspace{10pt}}*{4}{>{\raggedleft\arraybackslash}X}@{}}
\toprule
& \multicolumn{4}{c}{\textbf{Round 1 (uninformed prior)}} & \multicolumn{4}{c}{\textbf{Round 2 ($+Q$-guided search)}}\\
\cmidrule(lr){2-5}\cmidrule(l){6-9}
Task & \shortstack[r]{Logical\\chunks} & \shortstack[r]{New\\edges} & \shortstack[r]{Cache\\hit (\%)} & \shortstack[r]{Search\\steps} & \shortstack[r]{Logical\\chunks} & \shortstack[r]{New\\edges} & \shortstack[r]{Cache\\hit (\%)} & \shortstack[r]{Search\\steps}\\
\midrule
Handover Mic & 14,681 & 8,353 & 43.1 & 405,445 & 13,776 & 7,134 & 48.2 & 350,133\\
Lift Pot & 8,916 & 3,945 & 55.8 & 187,141 & 8,262 & 3,336 & 59.6 & 158,851\\
Move Pillbottle Pad & 8,808 & 2,542 & 71.1 & 120,843 & 8,623 & 2,379 & 72.4 & 113,325\\
Place Dual Shoes & 14,363 & 6,787 & 52.7 & 319,742 & 13,636 & 5,534 & 59.4 & 255,445\\
Place Fan & 10,084 & 3,876 & 61.6 & 185,969 & 9,785 & 3,645 & 62.7 & 174,052\\
Stamp Seal & 10,787 & 5,200 & 51.8 & 255,598 & 10,023 & 4,243 & 57.7 & 205,759\\
Turn Switch & 7,307 & 3,144 & 57.0 & 147,782 & 7,636 & 3,312 & 56.6 & 155,058\\
Bread Skillet & 9,373 & 3,255 & 65.3 & 153,910 & 9,194 & 3,197 & 65.2 & 152,191\\
Diverse Bottles & 10,402 & 5,447 & 47.6 & 263,325 & 9,944 & 4,769 & 52.0 & 226,725\\
Place A2B Left & 9,786 & 4,014 & 59.0 & 194,887 & 9,374 & 3,397 & 63.8 & 163,639\\
Place A2B Right & 9,593 & 3,676 & 61.7 & 177,990 & 9,276 & 3,321 & 64.2 & 159,820\\
\midrule
\textbf{Total (per round)} & \textbf{114,100} & \textbf{50,239} & \textbf{56.0} & \textbf{2,412,632} & \textbf{109,529} & \textbf{44,267} & \textbf{59.6} & \textbf{2,114,998}\\
\textbf{Cumulative (R1+R2)} & \multicolumn{4}{r@{\hspace{10pt}}}{\textit{56,320 simulations across 440 trees/round:}} & \textbf{223,629} & \textbf{94,506} & \textbf{57.7} & \textbf{4,527,630}\\
\bottomrule
\end{tabularx}
\end{table*}

\subsection{Training example construction}
All non-duplicate successful trajectories are retained as ordered observation--action sequences, including alternative solutions that share prefixes. Executed candidates from the same node are grouped with their backed-up empirical returns. Successful actions provide policy targets, while both zero- and positive-return candidates train the evaluator.

Before refinement, current-round experience is combined with retained earlier data. On RoboTwin, earlier successful trajectories supplement only scenes with no success in the current round. On EmbodiedBench, experience from all rounds is merged and duplicate plans are removed by exact string matching. All examples from the same initial scene remain in the same training or validation split across rounds.

\section{Training Configurations}
\label{sec:supp_policy}
\subsection{Policy optimization and source reduction}
\label{sec:supp_training_settings}
RoboTwin refinement updates the action expert and action/time projections while freezing the pretrained visual-language representation. Input processing and action normalization follow the base policy. Trainable parameters are stored in FP32, with BF16 autocast during training. Table~\ref{tab:supp_optimizer} summarizes policy training for the three core StED refinement benchmarks and the separate ManiSkill adaptation study. Reported RoboTwin refinement models use the checkpoint at 10,000 updates. The three core benchmarks use AdamW with a cosine learning-rate schedule. EmbodiedBench uses $\max(1,\lfloor0.03U\rfloor)$ warmup updates, where $U$ is the number of optimizer updates per refinement round.

\begin{table*}[!t]
\centering\small\setlength{\tabcolsep}{4pt}
\renewcommand{\arraystretch}{1.12}
\caption{\textbf{Policy training settings.} Batch sizes are global; update counts are per round. A/T denotes action/time modules.}
\label{tab:supp_optimizer}
\begin{tabularx}{\textwidth}{@{}p{0.27\textwidth}*{4}{>{\centering\arraybackslash}X}@{}}
\toprule
\textbf{Setting} & \textbf{RoboTwin} & \textbf{EB-Habitat} & \textbf{EB-Navigation} & \textbf{ManiSkill}\\
\midrule
Batch size (trajectory + node) & 32 (16 + 16) & 32 (16 + 16) & 64 (32 + 32) & 64 (32 + 32)\\
Peak learning rate & $2.5\times10^{-5}$ & $2\times10^{-4}$ & $2\times10^{-4}$ & $1\times10^{-4}$\\
Minimum learning rate & $2.5\times10^{-6}$ & $0$ & $0$ & $1\times10^{-5}$\\
Warmup steps & 1,000 & 3 & 1 & 100\\
Training steps per round & 10,000 & 120 & 45 & 8,000\\
Weight decay & $10^{-10}$ & $0$ & $0$ & $10^{-10}$\\
Maximum gradient norm & 1.0 & 1.0 & 1.0 & 1.0\\
\midrule
Candidate temperature $\tau$ & 0.8 & 1.0 & 1.0 & 0.8\\
Advantage clip $c_A$ & 3 & 3 & 3 & 3\\
Source coefficient $\lambda$ & 0.3 & 0.3 & 0.3 & 0.3\\
\midrule
Trainable modules & Action expert + A/T & Attention/MLP LoRA & Attention/MLP LoRA & All-linear LoRA, A/T\\
LoRA rank / scaling / dropout & --- & 8 / 16 / 0.05 & 8 / 16 / 0.05 & 32 / 16 / 0.0\\
Trainable parameter precision & FP32 & BF16 & BF16 & FP32\\
Input token limit / sequence length & 200 & 4,096 & 8,192 & 1,024\\
\bottomrule
\end{tabularx}
\end{table*}

For the RoboTwin cross-method comparison, we preserve each method's native environment-interaction and data-construction procedure, while standardizing policy optimization to a global batch size of 32 training examples per update and 20,000 optimizer updates in total. This matches StED's cumulative budget across two refinement rounds of 10,000 updates each. The corresponding environment-interaction budgets are reported separately in Table~\ref{tab:supp_collection_budgets}.

\paragraph{Source-wise normalization.}
Let $e_{bhd}$ be the elementwise squared error in the flow-matching objective~(Eq.~\eqref{eq:fm}), $m_{bh}$ the valid-timestep mask, and $D_{\rm phys}=14$ the physical action dimension. For source $j\in\{\mathrm{success},\mathrm{tree}\}$, we compute
\begin{equation}
\mathcal L_j=
\frac{\sum_{b:\,\mathrm{src}(b)=j}\sum_{h,d\le D_{\rm phys}}m_{bh}e_{bhd}}
{D_{\rm phys}\sum_{b:\,\mathrm{src}(b)=j}\sum_hm_{bh}}.
\label{eq:supp_source_reduction}
\end{equation}
This averages each source over its own valid action elements before mixing the losses. Candidate weighting is implemented by sampling, so the sampled loss receives no second multiplicative weight. Within the successful-trajectory stream, sampling is uniform over tasks, then trajectories, then valid frames.

EmbodiedBench refinement uses token supervision with prompt tokens masked and trains for three epochs per refinement round.

\subsection{Sampling-weight configuration}
We use sampling temperature $\tau=0.8$ on RoboTwin and $\tau=1.0$ on both EmbodiedBench suites, with advantage clip $c_A=3$ throughout. On RoboTwin, the task--depth normalization scale is the median candidate-return range over training nodes, with a lower bound of 0.01. A task--depth group uses its own scale only when it contains at least 32 eligible nodes; otherwise, normalization falls back to the task-wide and then global median.

Node means and normalization ranges use all valid executed siblings before restricting the sampling support to successful candidates ($Q_{v,i}>0$). The distribution is renormalized over this support. The temperature controls how strongly sampling favors higher-valued actions, while clipping limits concentration on a single candidate. The EB-Hab and EB-Nav settings are reported separately in Table~\ref{tab:supp_optimizer}.

\paragraph{Corpus statistics and weighting example.}
Table~\ref{tab:supp_node_example} illustrates the resulting sampling distribution at a real root node: value weighting assigns nearly $1.9\times$ higher sampling probability to the highest-return actions ($0.10876$ vs.\ $0.05822$) while preserving nonzero supervision on intermediate successful alternatives and masking zero-return branches.

\begin{table}[!htbp]
\centering\small\setlength{\tabcolsep}{5pt}
\renewcommand{\arraystretch}{1.1}
\caption{\textbf{Value-weighted supervision at one node.} A Move Pillbottle Pad root node with 12 executed candidates ($\tau=0.8$, $c_A=3$, and task--depth normalization scale $\sigma_{k,0}=0.366032$). Equal-return candidates are grouped; probabilities $p_i$ are reported per candidate.}
\label{tab:supp_node_example}
\begin{tabularx}{\linewidth}{@{}Xrr@{}}
\toprule
Empirical return $Q$ & Candidates & Probability $p_i$\\
\midrule
0.36603 & 8 & 0.10876\\
0.24402 & 1 & 0.07170\\
0.18302 & 1 & 0.05822\\
0.00000 & 2 & 0.00000\\
\bottomrule
\end{tabularx}
\end{table}

\subsection{Evaluator architecture and loss definitions}
\label{sec:supp_evaluator}
All three evaluators use a Qwen3.5-0.8B backbone~\cite{qwen2026qwen35} and $1024\rightarrow512\rightarrow1$ value-head MLPs with GELU. LoRA is applied to attention and MLP projections with rank 16, scaling 32, and dropout 0.05. RoboTwin uses one scalar head with LayerNorm; the two EmbodiedBench suites each train an ensemble of five heads with input dropout 0.1 and bootstrapped head masking ($p=0.8$). At deployment and search scoring, candidate actions are evaluated by the ensemble mean of the five heads.

RoboTwin camera images are resized to $224\times224$, and continuous candidates are quantile-normalized and represented by 64 action tokens. EmbodiedBench candidates are serialized executable plans. Training uses AdamW with peak learning rate $10^{-4}$, batch size 4 node groups per device, Huber transition $\delta=1.0$, and ranking coefficient $\lambda_{\rm rank}=0.4$. RoboTwin uses a cosine schedule with a $10^{-6}$ minimum learning rate and 200 warmup updates over three epochs; both EmbodiedBench suites use a constant $10^{-4}$ learning rate without warmup, over five and three epochs, respectively.

On RoboTwin, the evaluator is trained on the shared-state groups with the loss of Eq.~\eqref{eq:qtraining},
\begin{equation}
\mathcal L_Q=\mathcal L_{\rm value}+\lambda_{\rm rank}\mathcal L_{\rm rank},
\end{equation}
where the value-regression loss over the valid visited candidates $\mathcal M$ is
\begin{equation}
\mathcal L_{\rm value}=\frac{1}{|\mathcal M|}
\sum_{(v,i)\in\mathcal M}h_\delta\big(\widehat Q_\phi(x_v,a_{v,i})-Q_{v,i}\big),
\end{equation}
with
\begin{equation}
h_\delta(e)=\begin{cases}e^2/(2\delta),&|e|<\delta,\\|e|-\delta/2,&\text{otherwise},\end{cases}
\end{equation}
and the ranking loss is a hinge loss over the ordered sibling pairs $\mathcal P=\{(v,i,j):Q_{v,i}>Q_{v,j}\}$:
\begin{equation}
\mathcal L_{\rm rank}=\frac{1}{|\mathcal P|}\sum_{(v,i,j)\in\mathcal P}\max\big(0,\,m-\Delta\widehat Q_{v,ij}\big),
\end{equation}
with pairwise score difference $\Delta\widehat Q_{v,ij}=\widehat Q_\phi(x_v,a_{v,i})-\widehat Q_\phi(x_v,a_{v,j})$ and margin $m=0.05$. When $|\mathcal P|=0$, $\mathcal L_{\rm rank}$ evaluates to zero. Equal-return candidate pairs ($Q_{v,i}=Q_{v,j}$) are excluded, and the evaluator trains on both zero- and positive-return candidates.
Here $\delta$ sets the Huber transition, $m$ controls the separation margin between sibling actions, and $\lambda_{\rm rank}$ balances ranking against value regression.

\section{Diagnostic Study Configuration}
\label{sec:supp_diagnostics}
\label{sec:supp_analysis}
\subsection{Matched groups and GAK similarity}
The EB-Habitat diagnostic uses the first 30 training initials from each of four sets: Base, Common Sense, Complex Instruction, and Visual Appearance. We retain successful rollout records with no invalid executed actions or malformed/empty outputs, and an executed length within two actions of the shortest observed clean success for that initial. Requiring at least five eligible records yields 57 initials, with 24/8/14/11 from the four sets.

For each initial, we select the low-diversity (Similar-3) and high-diversity (Diverse-3) three-record subsets using normalized Global Alignment Kernel (GAK) similarity, as in Sec.~\ref{sec:pre_study}: Similar-3 maximizes and Diverse-3 minimizes mean pairwise similarity. Initial scenes, executed-length distributions, and valid decision-node counts are matched between the two conditions, and Table~\ref{tab:supp_diversity_setup} gives the matched data sizes.

\begin{table}[!htbp]
\centering\small\setlength{\tabcolsep}{5pt}
\renewcommand{\arraystretch}{1.12}
\caption{\textbf{Matched EB-Habitat training data.} Sizes are per condition; padding is applied symmetrically.}
\label{tab:supp_diversity_setup}
\begin{tabularx}{\linewidth}{@{}Xrr@{}}
\toprule
Quantity & Similar-3 & Diverse-3\\
\midrule
Initials & 57 & 57\\
Trajectories per initial & 3 & 3\\
Trajectory records & 171 & 171\\
Unique state--action pairs (decision examples) & 236 & 236\\
Padding rows & 4 & 4\\
Final training rows & 240 & 240\\
\bottomrule
\end{tabularx}
\end{table}

\paragraph{Executed action features.}
GAK~\cite{cuturi2011gak} similarity is computed on the executed action sequences as follows. An executed trajectory is a nonempty sequence $x=(x_1,\ldots,x_{T_x})$ of at most 30 categorical actions. Each action has a unit one-hot representation $z(a)\in\mathbb R^{70}$, so squared distance is zero for equal actions and two otherwise. No visual or language embedding is used. The Gaussian and corrected local kernels are
\begin{equation}
g_{ij}=\exp\!\left(-\frac{\|z(x_i)-z(y_j)\|^2}{2\sigma^2}\right),
\quad \kappa_{ij}=\frac{g_{ij}}{2-g_{ij}}.
\end{equation}
The alignment recurrence is
\begin{equation}
A_{i,j}=\kappa_{ij}\big(A_{i-1,j}+A_{i,j-1}+A_{i-1,j-1}\big),
\end{equation}
with $A_{0,0}=1$ and zero boundaries elsewhere. Using ordinary float64 arithmetic, we obtain $K_\sigma(x,y)=A_{T_x,T_y}$ and normalize it as
\begin{equation}
\operatorname{GAK}_\sigma(x,y)=
\frac{K_\sigma(x,y)}{\sqrt{K_\sigma(x,x)K_\sigma(y,y)}}.
\end{equation}
Higher GAK indicates more similar executed action sequences. Identical sequences have similarity one, including when they originate from different rollout records.

For the three records at initial $s$, we average only the three off-diagonal pairs:
\begin{equation}
G_s=\frac{1}{3}\sum_{1\leq i<j\leq3}
\operatorname{GAK}_\sigma(x_i,x_j).
\label{eq:supp_set_diversity}
\end{equation}
Subset scores average initials within each set; the overall score equally weights all 57 initials rather than the four subset means. Table~\ref{tab:supp_gak_results} reports the primary bandwidth $\sigma=1$ and sensitivity checks at $\sigma=0.5,2$.

\begin{table}[!htbp]
\centering\small\setlength{\tabcolsep}{2pt}
\renewcommand{\arraystretch}{1.1}
\caption{\textbf{Executed action-sequence similarity of the selected groups.} Normalized GAK similarity under matched data; upper block $\sigma=1$, lower block bandwidth sensitivity. Gaps use unrounded scores.}
\label{tab:supp_gak_results}
\begin{tabularx}{\linewidth}{@{}l r *{3}{>{\centering\arraybackslash}X}@{}}
\toprule
Subset & $n$ & Similar-3 & Diverse-3 & Gap\\
\midrule
Base & 24 & 0.765014 & 0.489063 & 0.275951\\
Common Sense & 8 & 0.745528 & 0.344341 & 0.401187\\
Complex Instr. & 14 & 0.680709 & 0.468267 & 0.212442\\
Visual App. & 11 & 0.876263 & 0.652514 & 0.223749\\
\midrule
Overall & 57 & 0.763042 & 0.495187 & 0.267855\\
\midrule
$\sigma=0.5$ & 57 & 0.691742 & 0.401813 & 0.289930\\
$\sigma=2.0$ & 57 & 0.875874 & 0.727538 & 0.148336\\
\bottomrule
\end{tabularx}
\end{table}

\subsection{Diagnostic training and policy evaluation}
\paragraph{EB-Habitat cross-trajectory diagnostic.}
For this diagnostic, each condition independently fine-tunes Qwen3.5-4B with fresh LoRA adapters under the same optimization budget, using an effective batch of eight decision examples. Both conditions use learning rate $2\times10^{-4}$, cosine scheduling, warmup ratio 0.03, LoRA rank/scaling/dropout 8/16/0.05, BF16, gradient checkpointing, sequence length 4,096, and training seed 42. This is supervised policy fine-tuning, separate from the main multi-round tree-loss training.

During evaluation, each checkpoint is evaluated across held-out episodes using direct execution ($K=1$, temperature 1.0) without evaluator or simulator lookahead, $500\times500$ RGB observations, and five textual examples. Plans contain at most ten actions; episodes allow 30 actions and at most five invalid actions. As reported in Sec.~\ref{sec:pre_study} and Fig.~\ref{fig:diagnostic}(a), training on structurally diverse trajectories yields greater overall policy improvement (40.79\% vs.\ 34.21\%) over training on low-diversity alternatives under matched training budgets.

\paragraph{RoboTwin within-state diagnostic.}
For the RoboTwin within-state diagnostic, uniform and value-weighted supervision yield 229 and 235 successes in round 1, and 226 and 244 in round 2, respectively, out of 330 trials per comparison. These are single-evaluation diagnostics; the dashed Base reference in Fig.~\ref{fig:diagnostic}(b) is 219/330. 
The w/o $\mathcal{L}_\text{tree}$ ablation in Table~\ref{tab:ablation} instead removes node supervision entirely ($\lambda=0$);
it is distinct from this uniform-versus-weighted comparison.

\subsection{Exploration Trade-offs under Finite Search Budgets}
\label{sec:supp_puct}
In Sec.~\ref{sec:search}, StED introduces enhanced branch exploration via Eq.~\eqref{eq:puct} to prevent tree search from prematurely collapsing onto a single dominant strategy. However, under a finite simulation budget per scene, exploration inherently entails a fundamental trade-off: an overly small $c_{\rm puct}$ leaves alternative viable paths unexplored, whereas an excessively large $c_{\rm puct}$ scatters the limited simulation quota across too many unpromising branches, depriving promising candidates of sufficient rollout depth and reliable return verification. To isolate the intrinsic exploration effect of the PUCT bonus in Eq.~\eqref{eq:puct} and analyze how this trade-off affects downstream policy distillation, we examine collection and learning dynamics under standard PUCT action selection (without the heuristic root visit quota) across an 8-fold range of exploration coefficients $c_{\rm puct}\in\{1,2,4,8\}$ over ten training epochs. For controlled diagnostic analysis, each checkpoint is evaluated across 120 validation episodes (20 per subset) under deterministic direct execution (temperature zero, $K=1$) without test-time search or evaluator assistance.

\begin{figure}[!htbp]
\centering
\includegraphics[width=\linewidth]{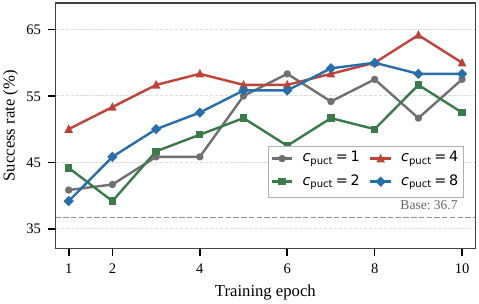}
\caption{\textbf{Exploration coefficient and downstream learning dynamics.} Policy performance across training epochs on 120 EB-Habitat episodes under different $c_{\rm puct}$ exploration strengths; the dashed line marks the unrefined policy (44/120).}
\label{fig:supp_puct}
\end{figure}

Figure~\ref{fig:supp_puct} illustrates the resulting learning trajectories. During experience collection, increasing $c_{\rm puct}$ systematically broadens behavioral coverage: over 180 scenes, coefficients $1, 2, 4$ increase root-candidate visitation coverage from 72.0\% to 89.2\% and 100.0\%, while diminishing the primary branch's visit share from 68.1\% to 56.0\% and 42.7\%, confirming that stronger exploration effectively counteracts behavioral collapse. Crucially, downstream policy learning directly reflects the underlying exploration--exploitation trade-off: while all configurations substantially surpass the unrefined base policy (44/120, 36.7\%), policy success does not scale monotonically with branch breadth (reaching 69, 63, 72, and 70 out of 120 for $c_{\rm puct}\in\{1,2,4,8\}$ at the final epoch). Instead, a moderate exploration strength ($c_{\rm puct}=4$) achieves the most effective equilibrium between acquiring diverse behavioral alternatives and retaining sufficient simulation budget to reliably verify their execution returns.

\subsection{Recursive-acquisition cohorts}
The RoboTwin acquisition curves use the 22 challenging RoboTwin 2.0 states of Fig.~\ref{fig:analysis}(a). These are the scenes for which the base policy's first-round search found no successful path within the first 16 MCTS simulations; the cohort is fixed in advance by this initial-difficulty criterion and is shared by all three curves. The EB-Habitat curves use a fixed 180-scene collection cohort. Table~\ref{tab:supp_collection} provides per-round and cumulative counts for both EmbodiedBench suites, which each use 180 fixed scenes.

\begin{table}[!htbp]
\centering\small\setlength{\tabcolsep}{4pt}
\caption{\textbf{EmbodiedBench acquisition counts.} Each suite uses the same 180 initial scenes across rounds; cumulative solved counts the union of scenes solved up to that round.}
\label{tab:supp_collection}
\begin{tabular}{@{}lrrr@{}}
\toprule
Round & Solved scenes & Success paths & Cumulative solved\\
\midrule
\multicolumn{4}{@{}l}{\emph{EB-Habitat}}\\
R0 & 107/180 & 140 & 107/180\\
R1 & 125/180 & 194 & 132/180\\
R2 & 131/180 & 213 & 145/180\\
\midrule
\multicolumn{4}{@{}l}{\emph{EB-Navigation}}\\
R0 & 156/180 & 597 & 156/180\\
R1 & 162/180 & 660 & 168/180\\
R2 & 170/180 & 1020 & 175/180\\
\bottomrule
\end{tabular}
\end{table}

Complementing the EB-Habitat curves in Fig.~\ref{fig:analysis}(b), Table~\ref{tab:supp_collection} shows that EB-Navigation exhibits the same trend, with cumulative solved-scene coverage growing from 156/180 to 175/180 while successful trajectories rise from 597 to 1020.

\section{Extended Quantitative Results}
\label{sec:supp_extended}
\subsection{Task-level RoboTwin variability}
Table~\ref{tab:main} cannot accommodate the per-task standard deviations for every method and task, so Table~\ref{tab:supp_robotwin_full} reports the complete mean $\pm$ sample standard deviation across all eleven tasks. Each task uses three evaluations of a fixed checkpoint on the same thirty scenes. Avg.~SR is computed within each evaluation before calculating its mean and sample standard deviation across repetitions.
\begin{table*}[!tp]
\centering
\small
\setlength{\tabcolsep}{3pt}
\renewcommand{\arraystretch}{1.12}
\def\rtfull#1#2{\mbox{\ensuremath{#1}\,{\footnotesize\ensuremath{\pm}\,#2}}}
\caption{\textbf{Complete RoboTwin results.} Success rates (\%), reported as mean $\pm$ sample standard deviation over three evaluations of a fixed checkpoint on identical scenes. Each task has thirty scenes; Avg. SR is the eleven-task mean. $+Q$ denotes evaluator selection. Best means are bold and second-best distinct means underlined.}
\label{tab:supp_robotwin_full}
\begin{tabularx}{\textwidth}{@{}p{0.17\textwidth}*{6}{>{\centering\arraybackslash}X}@{}}
\toprule
Method & \shortstack{Handover\\Mic} & \shortstack{Lift\\Pot} & \shortstack{Move Pill-\\bottle Pad} & \shortstack{Place Dual\\Shoes} & \shortstack{Place\\Fan} & \shortstack{Stamp\\Seal} \\
\midrule
Base & \rtfull{77.78}{5.09} & \rtfull{61.11}{8.39} & \rtfull{81.11}{6.94} & \rtfull{66.67}{6.67} & \rtfull{46.67}{12.02} & \rtfull{50.00}{11.55} \\
\midrule
SVA & \rtfull{76.67}{0.00} & \rtfull{58.89}{9.62} & \rtfull{74.44}{3.85} & \rtfull{70.00}{5.77} & \rtfull{56.67}{6.67} & \rtfull{61.11}{1.92} \\
TACO & \rtfull{85.56}{8.39} & \rtfull{52.22}{3.85} & \rtfull{80.00}{6.67} & \rtfull{74.44}{3.85} & \rtfull{45.56}{1.92} & \rtfull{47.78}{13.47} \\
BID & \rtfull{83.33}{3.33} & \rtfull{46.67}{3.33} & \rtfull{84.44}{10.18} & \rtfull{73.33}{6.67} & \rtfull{\mathbf{68.89}}{3.85} & \rtfull{57.78}{6.94} \\
RoboMonkey & \rtfull{73.33}{6.67} & \rtfull{47.78}{6.94} & \rtfull{71.11}{5.09} & \rtfull{68.89}{1.92} & \rtfull{44.44}{10.18} & \rtfull{51.11}{17.11} \\
\midrule
GRPO & \rtfull{74.44}{12.62} & \rtfull{58.89}{6.94} & \rtfull{77.78}{1.92} & \rtfull{71.11}{3.85} & \rtfull{56.67}{3.33} & \rtfull{61.11}{1.92} \\
PPO & \rtfull{82.22}{10.72} & \rtfull{56.67}{0.00} & \rtfull{74.44}{9.62} & \rtfull{66.67}{3.33} & \rtfull{\underline{67.78}}{6.94} & \rtfull{50.00}{3.33} \\
RECAP & \rtfull{62.22}{3.85} & \rtfull{40.00}{3.33} & \rtfull{64.44}{7.70} & \rtfull{62.22}{5.09} & \rtfull{44.44}{1.92} & \rtfull{26.67}{3.33} \\
AWR-FM & \rtfull{84.44}{7.70} & \rtfull{62.22}{11.71} & \rtfull{\mathbf{92.22}}{3.85} & \rtfull{68.89}{8.39} & \rtfull{50.00}{8.82} & \rtfull{\underline{63.33}}{14.53} \\
DSRL & \rtfull{\underline{90.00}}{0.00} & \rtfull{\underline{63.33}}{0.00} & \rtfull{\underline{86.67}}{0.00} & \rtfull{\mathbf{93.33}}{0.00} & \rtfull{53.33}{0.00} & \rtfull{60.00}{0.00} \\
\midrule
\textbf{StED-R1} & \rtfull{83.33}{6.67} & \rtfull{50.00}{6.67} & \rtfull{75.56}{8.39} & \rtfull{73.33}{14.53} & \rtfull{\underline{67.78}}{5.09} & \rtfull{46.67}{3.33} \\
\textbf{StED-R1 $+Q$} & \rtfull{80.00}{6.67} & \rtfull{58.89}{7.70} & \rtfull{80.00}{5.77} & \rtfull{71.11}{8.39} & \rtfull{62.22}{5.09} & \rtfull{54.44}{5.09} \\
\textbf{StED-R2} & \rtfull{\mathbf{93.33}}{3.33} & \rtfull{\mathbf{65.56}}{11.71} & \rtfull{\underline{86.67}}{3.33} & \rtfull{82.22}{6.94} & \rtfull{58.89}{7.70} & \rtfull{56.67}{0.00} \\
\textbf{StED-R2 $+Q$} & \rtfull{80.00}{11.55} & \rtfull{60.00}{3.33} & \rtfull{85.56}{5.09} & \rtfull{\underline{88.89}}{5.09} & \rtfull{58.89}{6.94} & \rtfull{\mathbf{64.44}}{1.92} \\
\bottomrule
\end{tabularx}
\par\medskip
\begin{tabularx}{\textwidth}{@{}p{0.17\textwidth}*{5}{>{\centering\arraybackslash}X}>{\columncolor{oursblue}[\tabcolsep][0pt]\centering\arraybackslash}X@{}}
\toprule
Method & \shortstack{Turn\\Switch} & \shortstack{Bread\\Skillet} & \shortstack{Diverse\\Bottles} & \shortstack{Place A2B\\Left} & \shortstack{Place A2B\\Right} & \shortstack{Avg. SR\\(\%) $\uparrow$} \\
\midrule
Base & \rtfull{57.78}{1.92} & \rtfull{74.44}{1.92} & \rtfull{61.11}{6.94} & \rtfull{80.00}{3.33} & \rtfull{70.00}{6.67} & \rtfull{66.06}{0.80} \\
\midrule
SVA & \rtfull{54.44}{1.92} & \rtfull{66.67}{5.77} & \rtfull{58.89}{1.92} & \rtfull{84.44}{3.85} & \rtfull{74.44}{3.85} & \rtfull{66.97}{1.21} \\
TACO & \rtfull{47.78}{1.92} & \rtfull{68.89}{7.70} & \rtfull{\mathbf{84.44}}{5.09} & \rtfull{85.56}{3.85} & \rtfull{72.22}{5.09} & \rtfull{67.68}{2.58} \\
BID & \rtfull{53.33}{5.77} & \rtfull{78.89}{8.39} & \rtfull{67.78}{5.09} & \rtfull{85.56}{5.09} & \rtfull{\mathbf{90.00}}{3.33} & \rtfull{71.82}{1.09} \\
RoboMonkey & \rtfull{\mathbf{67.78}}{5.09} & \rtfull{63.33}{5.77} & \rtfull{58.89}{8.39} & \rtfull{\underline{88.89}}{3.85} & \rtfull{\underline{80.00}}{5.77} & \rtfull{65.05}{3.04} \\
\midrule
GRPO & \rtfull{56.67}{3.33} & \rtfull{73.33}{12.02} & \rtfull{65.56}{10.72} & \rtfull{85.56}{5.09} & \rtfull{67.78}{3.85} & \rtfull{68.08}{1.72} \\
PPO & \rtfull{60.00}{8.82} & \rtfull{74.44}{3.85} & \rtfull{57.78}{10.18} & \rtfull{\mathbf{94.44}}{3.85} & \rtfull{75.56}{10.18} & \rtfull{69.09}{1.89} \\
RECAP & \rtfull{60.00}{5.77} & \rtfull{65.56}{7.70} & \rtfull{51.11}{10.72} & \rtfull{85.56}{1.92} & \rtfull{60.00}{5.77} & \rtfull{56.57}{0.70} \\
AWR-FM & \rtfull{55.56}{5.09} & \rtfull{75.56}{3.85} & \rtfull{58.89}{5.09} & \rtfull{84.44}{1.92} & \rtfull{75.56}{5.09} & \rtfull{70.10}{0.97} \\
DSRL & \rtfull{\underline{63.33}}{0.00} & \rtfull{70.00}{0.00} & \rtfull{80.00}{0.00} & \rtfull{86.67}{0.00} & \rtfull{63.33}{0.00} & \rtfull{73.64}{0.00} \\
\midrule
\textbf{StED-R1} & \rtfull{48.89}{18.36} & \rtfull{\underline{82.22}}{6.94} & \rtfull{80.00}{5.77} & \rtfull{82.22}{3.85} & \rtfull{74.44}{6.94} & \rtfull{69.49}{1.56} \\
\textbf{StED-R1 $+Q$} & \rtfull{53.33}{8.82} & \rtfull{70.00}{6.67} & \rtfull{61.11}{8.39} & \rtfull{80.00}{3.33} & \rtfull{76.67}{6.67} & \rtfull{67.98}{2.15} \\
\textbf{StED-R2} & \rtfull{47.78}{8.39} & \rtfull{\mathbf{83.33}}{5.77} & \rtfull{\mathbf{84.44}}{9.62} & \rtfull{83.33}{0.00} & \rtfull{73.33}{5.77} & \rtfull{\underline{74.14}}{1.22} \\
\textbf{StED-R2 $+Q$} & \rtfull{61.11}{3.85} & \rtfull{\mathbf{83.33}}{3.33} & \rtfull{\underline{83.33}}{0.00} & \rtfull{77.78}{3.85} & \rtfull{75.56}{1.92} & \rtfull{\mathbf{74.44}}{1.78} \\
\bottomrule
\end{tabularx}
\end{table*}

Among the reported baselines, DSRL~\cite{wagenmaker2025dsrl} controls a frozen action decoder through a learned latent-noise policy. With deterministic latent selection and decoding, changing the base policy's flow-noise seed does not introduce additional action variation, so its per-task success rates are identical across repetitions and the corresponding standard deviations are zero.

\subsection{ManiSkill adaptation}
To assess cross-platform generality (Sec.~\ref{sec:real}), we evaluate a single round of policy adaptation on the DM0.5 interface~\cite{dexmal2026opendm} across four Franka Panda manipulation tasks in ManiSkill~3~\cite{tao2024maniskill3}: \texttt{LiftPegUpright-v1}, \texttt{PlaceSphere-v1}, \texttt{StackCube-v1}, and \texttt{PickCube-v1}. This separate study uses a different policy interface from the three core refinement benchmarks; an input--output example appears in Appendix~\ref{sec:supp_protocol}.

\paragraph{Evaluation protocol.}
Each task is evaluated across 60 held-out episodes per seed (240 episodes total across the four tasks), with success determined by the official task predicate over three independent inference seeds. ManiSkill uses direct execution without test-time search; inference settings are summarized in Table~\ref{tab:supp_inference}. Table~\ref{tab:supp_maniskill} compares the base policy (trained on initial SFT demonstrations) with the refined StED checkpoint trained for 8,000 updates using Round~1 search-weighted experience.

Across the four tasks, StED raises the overall mean success rate from 37.36\% to 46.94\% (+9.58 percentage points). Higher mean success rates are observed on all four tasks, with the largest gains on \texttt{LiftPeg} (36.11\% $\to$ 59.45\%, +23.34 percentage points) and \texttt{PlaceSphere} (59.45\% $\to$ 68.89\%, +9.44 percentage points). Search settings follow Table~\ref{tab:supp_search_settings}, and policy optimization uses 8,000 updates (Table~\ref{tab:supp_optimizer}).
\par\smallskip\noindent
\begin{minipage}{\linewidth}
\captionsetup{hypcap=false}
\centering\footnotesize\setlength{\tabcolsep}{3pt}
\captionof{table}{\textbf{ManiSkill adaptation success rates (\%).} Mean $\pm$ sample standard deviation over three inference seeds. Best means in bold.}
\label{tab:supp_maniskill}
\begin{tabularx}{\linewidth}{@{}p{0.34\linewidth}*{2}{>{\centering\arraybackslash}X}r@{}}
\toprule
Task & Base & StED (R1) & $\Delta$\\
\midrule
\texttt{LiftPeg} & $36.11\pm3.47$ & $\mathbf{59.45\pm1.92}$ & $+23.34$\\
\texttt{PlaceSphere} & $59.45\pm4.20$ & $\mathbf{68.89\pm3.85}$ & $+9.44$\\
\texttt{StackCube} & $33.89\pm5.35$ & $\mathbf{35.56\pm6.93}$ & $+1.67$\\
\texttt{PickCube} & $20.00\pm3.33$ & $\mathbf{23.89\pm3.47}$ & $+3.89$\\
\midrule
\textbf{Average} & $37.36\pm1.58$ & $\mathbf{46.94\pm1.88}$ & $\mathbf{+9.58}$\\
\bottomrule
\end{tabularx}
\end{minipage}
\par\smallskip

\section{Real-Robot Adaptation and Qualitative Results}
\label{sec:supp_real}
\subsection{Shared real-data adaptation}
\label{sec:supp_real_data}
The real-robot study uses an AgileX PiPER-X dual-arm platform. We first collect alternative successful trajectories and shared-state action comparisons in the restorable simulator and use them to refine the policy. The comparison policy and simulation-refined policy are then adapted using the same real demonstration corpus and preprocessing, producing the deployed Base and StED checkpoints. Multi-trajectory construction therefore takes place in simulation; it does not require resetting the physical robot to the same intermediate state.

\paragraph{Simulation-to-real alignment.}
Simulation and physical execution share the same 14-dimensional state and action ordering, the same three camera views, and the same continuous gripper opening in $[0,1]$. Physical demonstrations are resampled by timestamp to 10\,Hz to match the deployed control frequency; each checkpoint uses normalization statistics computed from its own training data.

\paragraph{Shared demonstration corpus and adaptation settings.}
The physical demonstration corpus comprises 463 teleoperated trajectories across the six manipulation tasks reported in Table~\ref{tab:realmain} (\texttt{click\_bell}: 100, \texttt{move\_pillbottle\_pad}: 50, \texttt{pick\_dual\_bottles}: 100, \texttt{place\_mouse\_pad}: 64, \texttt{press\_stapler}: 52, \texttt{shake\_bottle}: 97). Both the Base and StED checkpoints adapt from their respective simulation-trained states on this shared dataset. During adaptation, the PaliGemma-2B vision-language backbone remains frozen; training updates exclusively the Gemma-300M action expert transformer and the action/time input--output projection MLPs. We optimize with AdamW ($\beta_1=0.9, \beta_2=0.95$, weight decay $10^{-10}$, and gradient clipping norm 1.0) using a peak learning rate of $1\times 10^{-5}$ decaying to $1\times 10^{-6}$ via a cosine schedule after a 500-step linear warmup. Training uses an effective global batch size of 48 across 10,000 optimizer steps (480,000 samples total) with FP32 parameter precision and BF16 autocast computation.

\begin{figure*}[!t]
\centering
\includegraphics[width=0.98\textwidth]{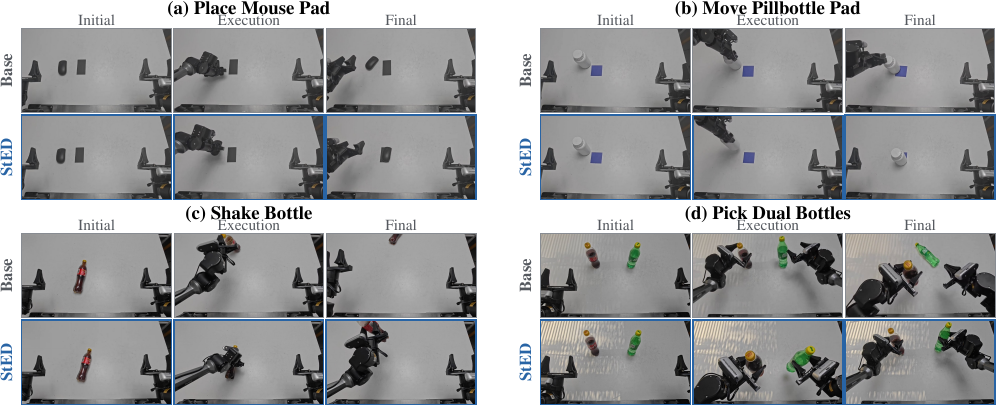}
\caption{\textbf{Qualitative physical rollout comparisons across four representative manipulation tasks.} Each panel contrasts direct execution under the Base policy (top row) against StED (bottom row) across matched stages (\emph{Initial}, \emph{Execution}, and \emph{Final}). StED demonstrates visibly improved spatial alignment, stable placement, and coordinated dual-arm manipulation. Representative rollout videos are available at \url{https://github.com/NJU-RL/StED}.}
\label{fig:supp_real_multitask}
\vspace{-6pt}
\end{figure*}

\subsection{Physical evaluation and execution comparisons}
\label{sec:supp_real_eval}
\raggedbottom
Base and StED use the same physical observation and action interfaces. Each policy is evaluated by direct execution on thirty trials per task, under matched initializations and separately from adaptation data. The six task-wise success counts are reported in Table~\ref{tab:realmain}.

\paragraph{Physical interface and execution protocol.}
Both deployed checkpoints observe three synchronized RGB cameras (overhead and left/right wrist views) together with the dual-arm joint and gripper state. The policy runs at 10\,Hz with 10-step flow denoising, predicting 50-step action chunks. To ensure smooth, continuous physical motion, the client maintains an asynchronous chunk queue (pre-fetching the next chunk when 30 steps remain) coupled with 50\,Hz execution-layer linear interpolation and smoothstep blending. Trials run up to 200 steps (20\,s) from verified initial poses, with representative rollouts shown in Fig.~\ref{fig:supp_real_multitask} and rollout videos released with our code at \url{https://github.com/NJU-RL/StED}. Table~\ref{tab:supp_real_interface} summarizes the shared interface.

\paragraph{Task-specific success criteria.}
All trials follow consistent physical scoring: \textbf{Click bell} depresses the mechanism to trigger an audible chime; \textbf{Move pillbottle pad} transports and places the bottle upright on the mat without toppling; \textbf{Pick dual bottles} lifts both bottles clear of the table ($\ge 5$\,cm) without slipping; \textbf{Place mouse pad} relocates and releases the mouse entirely within the mat; \textbf{Press stapler} compresses the stapler head through its stroke; and \textbf{Shake bottle} grasps, lifts, and laterally shakes the bottle $\ge 2$ times.

\begin{table}[!htbp]
\centering
\small
\setlength{\tabcolsep}{3pt}
\caption{\textbf{Physical deployment interface.} Shared observation and action settings for direct physical execution.}
\label{tab:supp_real_interface}
\begin{tabularx}{\linewidth}{@{}p{0.30\linewidth}X@{}}
\toprule
Entry & Setting \\
\midrule
Platform & AgileX PiPER-X dual arm with 100\,mm parallel grippers \\
Cameras & Three RealSense D435 (overhead, left/right wrist); $224{\times}224$ RGB \\
State / action & 14 dim: left $j_1$--$j_6$ + gripper, right $j_1$--$j_6$ + gripper; gripper $0$ closed, $1$ open \\
Control pipeline & 10\,Hz policy with asynchronous chunk pre-fetching; 50\,Hz execution-layer interpolation and smoothstep blending \\
Safety & Slew limit 1.5\,rad/s; tracking abort 0.30\,rad over 10 cycles; physical e-stop \\
Inference & JAX OpenPI $\pi_{0.5}$ policy server over WebSocket \\
\bottomrule
\end{tabularx}
\vspace{-4pt}
\end{table}

Figure~\ref{fig:supp_real_multitask} presents qualitative stage-by-stage physical rollout comparisons between Base and StED across four representative tasks (\texttt{Place Mouse Pad}, \texttt{Move Pillbottle Pad}, \texttt{Shake Bottle}, and \texttt{Pick Dual Bottles}). Representative rollout videos and code are available at \url{https://github.com/NJU-RL/StED}.

\subsection{Physical Behavioral Improvements and Qualitative Observations}
\label{sec:supp_real_failures}
Across 180 physical trials per policy, StED raises the overall success rate from 38.3\% (Base) to 57.8\% (+19.5 percentage points). Examining physical rollouts illustrates how the benefits of structured experience distillation manifest in physical execution under identical real-world setups:

\paragraph{Robust spatial alignment and approach margin.}
Under placement variations and camera perspective shifts, the Base policy exhibits narrow approach paths that occasionally graze or displace targets. In contrast, StED demonstrates greater spatial tolerance, centering reliably onto targets despite visual perspective shifts, consistent with substantial gains on \texttt{place\_mouse\_pad} (43.3\% $\to$ \textbf{80.0\%}) and \texttt{move\_pillbottle\_pad} (43.3\% $\to$ \textbf{63.3\%}; Fig.~\ref{fig:supp_real_multitask}a,b).

\paragraph{Decisive grasp acquisition and dynamic manipulation.}
On dynamic tasks such as \texttt{shake\_bottle}, the Base policy often struggles with initial grasp acquisition under friction and viewpoint variations, frequently knocking the bottle over or failing to establish a secure grip before lifting. In contrast, StED exhibits decisive pre-grasp centering, firmly encloses the bottle, and executes continuous 3D lifting followed by stable lateral shaking without slippage (Fig.~\ref{fig:supp_real_multitask}c).

\paragraph{Bimanual coordination and contact resistance.}
On coordinated bimanual manipulation (\texttt{pick\_dual\_bottles}), StED exhibits coordinated dual-arm lifting with fewer premature drops (53.3\% $\to$ \textbf{70.0\%}; Fig.~\ref{fig:supp_real_multitask}d). Tasks with mechanical resistance (\texttt{click\_bell}, \texttt{press\_stapler}) account for half of remaining failures (37/76), where applying sustained downward force is challenging under vision-based position control. Overall, qualitative rollouts confirm that without online search, policies refined via structured experience distillation achieve visibly superior spatial tolerance, continuity, and physical task stability.

\FloatBarrier
\end{document}